\pdfoutput=1
\documentclass{article}

\usepackage{iclr2027_conference,times}

\usepackage[T1]{fontenc}
\usepackage{booktabs}
\usepackage{multirow}
\usepackage{array}
\usepackage{amsmath,amssymb}
\usepackage{graphicx}
\usepackage{xcolor}
\usepackage{microtype}
\usepackage{subcaption}
\usepackage{enumitem}
\usepackage{placeins}
\usepackage{float}
\usepackage{pgfplots}
\usepgfplotslibrary{fillbetween}
\usepackage{hyperref}
\hypersetup{hidelinks,
  pdftitle={PROPEL: Global Evolutionary Latents for Autoregressive Protein Language Models},
  pdfauthor={Jingbang Chen, Chunhe Wang, Edouardo Honig, Deqian Kong, Jianwen Xie, Ying Nian Wu}}
\pgfplotsset{compat=1.18}

\AtBeginDocument{%
  \setlength{\abovedisplayskip}{5pt plus 2pt minus 2pt}%
  \setlength{\belowdisplayskip}{5pt plus 2pt minus 2pt}%
  \setlength{\abovedisplayshortskip}{3pt plus 1pt minus 1pt}%
  \setlength{\belowdisplayshortskip}{4pt plus 1pt minus 2pt}}
\usetikzlibrary{arrows.meta,positioning,calc,patterns,decorations.pathreplacing}

\definecolor{sLatent}{HTML}{004488}      %
\definecolor{sConstrained}{HTML}{4477AA} %
\definecolor{sHomolog}{HTML}{117733}     %
\definecolor{sLabel}{HTML}{CC79A7}       %
\definecolor{sWeight}{HTML}{D55E00}      %
\definecolor{divNeg}{HTML}{CC6677}       %
\definecolor{sBase}{HTML}{8E959E}        %
\definecolor{seqHi}{HTML}{004488}        %
\definecolor{seqMid}{HTML}{4477AA}
\definecolor{seqLo}{HTML}{6699CC}        %
\definecolor{inkPri}{HTML}{10141A}       %
\definecolor{inkSec}{HTML}{454C57}       %
\definecolor{inkMut}{HTML}{6E757F}       %
\definecolor{axisRl}{HTML}{8B939D}       %
\definecolor{gridLn}{HTML}{D3D8E0}       %
\definecolor{panelBg}{HTML}{EDF1F6}

\definecolor{sWeightTx}{HTML}{B55000}    %
\definecolor{divNegTx}{HTML}{AD5765}     %
\definecolor{sLabelTx}{HTML}{9F5E82}     %
\definecolor{sBaseTx}{HTML}{6F747B}      %

\pgfplotsset{
  every axis/.append style={
    font=\footnotesize,
    label style={font=\small,text=inkSec},
    tick label style={font=\footnotesize,text=inkSec},
    axis line style={axisRl,line width=.6pt,line cap=rect},
    axis x line*=bottom, axis y line*=left,
    tick align=outside, tickpos=left,
    major tick length=2.2pt, minor tick length=0pt,
    xtick style={axisRl,line width=.6pt},
    ytick style={axisRl,line width=.6pt},
    grid style={gridLn,line width=.4pt},
    axis on top=false,
    legend cell align=left,
    legend style={draw=none,fill=none,font=\scriptsize,inner sep=1.5pt,text=inkSec},
    enlarge x limits=false, enlarge y limits=false,
    scaled ticks=false,
  },
}
\pgfplotsset{panel title/.style={title style={at={(0,1.045)},anchor=south west,
  font=\small,text=inkPri}}}
\tikzset{
  ann/.style     ={font=\scriptsize,text=inkSec,inner sep=1.2pt},
  annBold/.style ={font=\scriptsize\bfseries,text=sLatent,inner sep=1.2pt,
                   execute at begin node=\boldmath},
  annMut/.style  ={font=\scriptsize,text=inkMut,inner sep=1.2pt},
  serLab/.style  ={font=\scriptsize,inner sep=1.5pt},
}

\tikzset{
  processbox/.style={rounded corners=3pt,draw=gridLn,line width=.7pt,
    fill=panelBg,align=center,inner xsep=6pt,inner ysep=5pt},
  callout/.style={rounded corners=2pt,draw=gridLn,fill=white,
    align=center,inner sep=3pt,font=\scriptsize,text=inkSec},
  flowarrow/.style={-{Latex[length=2.2mm,width=1.6mm]},line width=.9pt,draw=inkMut},
}
\newcommand{\zfam}{z_{\mathrm{fam}}}
\newcommand{\zadapt}{z_{\mathrm{adapt}}}
\newcommand{\dz}{\Delta z}

\title{PROPEL: Global Evolutionary Latents for\\Autoregressive Protein Language Models}
\author{%
Jingbang Chen$^{1}$, Chunhe Wang$^{1}$, Edouardo Honig,\\
\textbf{Deqian Kong$^{1}$, Jianwen Xie$^{2}$, Ying Nian Wu$^{1}$}\\[3pt]
$^{1}$University of California, Los Angeles\qquad $^{2}$Lambda}

\iclrfinalcopy

\begin{document}
\raggedbottom
\maketitle

\begin{abstract}
Autoregressive protein language models capture rich sequence regularities, but represent protein family information implicitly through shared model parameters and token-level hidden states. We introduce PROPEL (Protein Retargeting by Optimized Posterior over Evolutionary Latents), an autoregressive protein language model with a compact global representation of evolutionary context that complements local autoregressive modeling. A target-specific latent state is shared across the sequence and injected into every decoder layer through cross-attention, separating persistent family-level information from token-level sequence computation. The latent is inferred through iterative variational optimization without an encoder, while the backbone remains frozen at inference time. This representation provides a reusable interface for incorporating both unlabelled homologs and limited fitness supervision, while preserving a single autoregressive model for variant scoring and sequence generation. Across 217 ProteinGym substitution assays, increasing posterior optimization from 16 to 128 steps improves grouped Spearman correlation from $0.209$ to $0.360$ without fitness labels or backbone updates. With limited experimental supervision, refining the same representation enables parameter-efficient adaptation and improved fitness prediction beyond the labelled sequence neighborhood. These results demonstrate the potential of explicit global representations for inference-time refinement and efficient target adaptation in autoregressive protein language models.
\end{abstract}

\section{Introduction}
\label{sec:intro}

A deep mutational scan of protein G's B1 domain measured $149{,}360$ four-site variants
\citep{wu2016spg1}. Conditioned on that domain's homologs alone, PROPEL---the 60M-parameter model in
this paper---ranks its $147{,}193$ triple and quadruple mutants at Spearman $\rho=-.049$.
Refining PROPEL's latent state using the $2{,}167$ measured singles and doubles, without
updating any of its 60.1 million weights, improves the same ranking to $\rho=.459$
(Table~\ref{tab:assays}). This example illustrates how a target-specific representation can
incorporate experimental information without modifying the shared model parameters.

Existing methods incorporate target-specific information through different mechanisms. Supervised
predictors fit a head on frozen embeddings \citep{notin2023proteinnpt,groth2024kermut};
preference-aligned generators fine-tune model weights for each assay
\citep{bhatnagar2025progen3}; parameter-efficient methods reduce the number of trainable
parameters through compact weight updates \citep{hu2022lora}; and homolog-conditioned methods
incorporate evolutionary context during prediction \citep{truong2023poet,rao2021msatransformer}.
These approaches offer different tradeoffs between prediction accuracy, adaptation cost, and
support for generation. A supervised prediction head does not directly modify the generative
distribution, while weight adaptation modifies the model's parameterization and explicit homolog
conditioning can incur repeated context-processing costs. Homolog-conditioned predictors remain
among the most accurate zero-shot variant-effect models. Our goal is to complement these approaches
with a compact conditioning representation that can incorporate both label-free evolutionary
information and experimental fitness measurements, and that directly conditions an autoregressive decoder.

\begin{figure}[!htbp]
\centering
\resizebox{\textwidth}{!}{%
\begin{tikzpicture}[x=1cm,y=1cm,font=\scriptsize]
\useasboundingbox (0,0) rectangle (13.85,6.30);

\tikzset{
  seq/.style={font=\fontsize{5.3}{6.2}\ttfamily,inner xsep=2.6pt,inner ysep=1.6pt,
              rounded corners=1pt,fill=#1!13,text=inkPri,draw=none},
  stage/.style={font=\fontsize{6.2}{7}\bfseries,text=white,inner sep=0pt,
                minimum size=3.9mm,circle,fill=inkPri},
  head/.style={font=\fontsize{7.6}{9}\bfseries,text=inkPri,inner sep=0pt},
  note/.style={font=\scriptsize,text=inkMut,inner sep=0pt},
  emph/.style={font=\scriptsize\bfseries,text=#1,inner sep=0pt},
  step/.style={rounded corners=2.5pt,draw=#1!45,line width=.55pt,fill=white,
               inner xsep=5pt,inner ysep=4pt,font=\scriptsize,text=inkPri},
  slot/.style={draw=sLatent!55,fill=sLatent!20,line width=.4pt,rounded corners=.5pt},
  slotON/.style={draw=sLatent,fill=sLatent,line width=.4pt,rounded corners=.5pt},
  lyr/.style={draw=inkMut!35,fill=white,line width=.45pt,rounded corners=1pt},
  lyrON/.style={draw=sLatent,fill=sLatent!8,line width=.9pt,rounded corners=1pt},
  thin/.style={-{Latex[length=1.9mm,width=1.4mm]},line width=.7pt,draw=#1},
}
\draw[gridLn,line width=.5pt] (4.62,.30) -- (4.62,5.86);
\draw[gridLn,line width=.5pt] (9.44,.30) -- (9.44,5.86);

\node[stage] (b1) at (.28,6.06) {1};
\node[head,anchor=west] at (.52,6.06) {Two sources write it};

\node[note,anchor=north west] at (.16,5.74) {unlabelled homologs};
\node[seq=sHomolog,anchor=north west] at (.16,5.54) {MKVLA\,.\,.\,GSTYQ};
\node[seq=sHomolog,anchor=north west] at (.16,5.24) {MQVIA\,.\,.\,GSSYH};
\node[seq=sHomolog,anchor=north west] at (.16,4.94) {LKVLS\,.\,.\,GATYQ};
\node[note,anchor=north west] at (.16,4.62) {$\le 8{,}152$ tokens, one row};
\draw[thin=sHomolog] (2.06,4.36) -- (2.06,4.14);
\node[step=sLatent,anchor=north west,align=left,text width=3.52cm] at (.16,4.12)
  {\textbf{variational inference}, $T$ steps\\[2.5pt]
   {\fontsize{5.5}{6.2}\selectfont
    $\min_{\phi}\ \mathbb{E}\!\left[-\log p_\theta(c\mid z)\right]$\\
    \hspace*{1.2em}$+\,\beta_{\mathrm{KL}}\,\mathrm{KL}$}\\[3pt]
   \textcolor{sLatent}{\textbf{no labels; $\theta$ frozen}}};

\node[note,anchor=north west] at (.16,2.56) {measured variants};
\node[seq=sLabel,anchor=north west] at (.16,2.36)
  {MKV\textcolor{divNegTx}{\textbf{D}}A\,.\,.\,GSTYQ\ \ $R{=}1.8$};
\node[seq=sLabel,anchor=north west] at (.16,2.06)
  {MKVLA\,.\,.\,G\textcolor{divNegTx}{\textbf{A}}TYQ\ \ $R{=}0.3$};
\draw[thin=sLabel] (2.06,1.80) -- (2.06,1.60);
\node[step=sLabel,anchor=north west,align=left,text width=3.52cm] at (.16,1.58)
  {\textbf{preference updates}, 20 steps\\[2.5pt]
   $z_{\mathrm{adapt}}=z_{\mathrm{fam}}+\gamma\,\Delta z$\\[3pt]
   \textcolor{sLabelTx}{\textbf{$\theta$ still frozen}}};

\draw[thin=sLatent,line width=1.15pt] (4.12,3.46) -- (4.88,3.46);
\draw[sLabel,line width=.9pt,-{Latex[length=1.9mm,width=1.4mm]},rounded corners=3pt]
  (4.12,1.02) -- (4.42,1.02) -- (4.42,3.26) -- (4.88,3.26);

\node[stage] (b2) at (4.90,6.06) {2};
\node[head,anchor=west] at (5.14,6.06) {One state, one narrow port};

\foreach \i in {0,...,23}{
  \fill[slot] (4.94+.176*\i,5.42) rectangle (4.94+.176*\i+.136,5.78);
}
\node[emph=sLatent,anchor=north] at (7.05,5.34)
  {$z\in\mathbb{R}^{24\times512}$ \;---\; $12{,}288$ values $=$ 48\,KiB};
\fill[sLatent!7] (4.94,5.02) -- (9.16,5.02) -- (8.10,4.70) -- (6.00,4.70) -- cycle;
\node[step=sLatent,anchor=north,align=center] at (7.05,4.68)
  {$U_\theta$ mixes \emph{all} 24 slots \ {\footnotesize(3 full-attention blocks)}};
\node[note,anchor=north] at (7.05,3.90) {$u$ reshaped to $12\times2\times512$};

\foreach \i in {0,...,11}{
  \fill[slot] (4.98+.352*\i,3.20) rectangle (4.98+.352*\i+.125,3.46);
  \fill[slot] (4.98+.352*\i+.145,3.20) rectangle (4.98+.352*\i+.27,3.46);
  \draw[sLatent!45,line width=.4pt,-{Latex[length=1.2mm,width=.95mm]}]
    (4.98+.352*\i+.14,3.16) -- (4.98+.352*\i+.14,2.88);
  \draw[lyr] (4.98+.352*\i,1.36) rectangle (4.98+.352*\i+.27,2.84);
}
\fill[slotON] (4.98+.352*6,3.20) rectangle (4.98+.352*6+.125,3.46);
\fill[slotON] (4.98+.352*6+.145,3.20) rectangle (4.98+.352*6+.27,3.46);
\draw[sLatent,line width=1pt,-{Latex[length=1.5mm,width=1.15mm]}]
  (4.98+.352*6+.14,3.16) -- (4.98+.352*6+.14,2.88);
\draw[lyrON] (4.98+.352*6,1.36) rectangle (4.98+.352*6+.27,2.84);
\node[note,anchor=north] at (7.05,1.26) {12 decoder layers, width 512};
\node[emph=sLatent,anchor=north,text width=4.1cm,align=center] at (7.05,1.00)
  {layer $i$ reads slots $2i{-}1,2i$ --- and no others};

\node[stage] (b3) at (9.72,6.06) {3};
\node[head,anchor=west] at (9.96,6.06) {One frozen decoder};

\node[step=inkMut,anchor=north,align=center] at (11.70,5.62)
  {$p_\theta(\cdot\mid z)$, 60.1M weights\\[1.5pt]
   12 layers $\times$ 512, 256-token window};
\node[emph=inkMut,anchor=north] at (11.70,4.66) {never updated, in any arm};

\draw[inkMut,line width=.6pt] (11.70,4.40) -- (11.70,4.16);
\draw[inkMut,line width=.6pt] (10.58,4.16) -- (12.82,4.16);
\draw[thin=inkMut] (10.58,4.16) -- (10.58,3.82);
\draw[thin=inkMut] (12.82,4.16) -- (12.82,3.82);

\node[step=sLatent,anchor=north,align=center] at (10.58,3.78)
  {\textbf{rank}\\[1.5pt] $\log p_\theta(y\mid z)$};
\node[step=sHomolog,anchor=north,align=center] at (12.82,3.78)
  {\textbf{decode}\\[1.5pt] $y\sim p_\theta(\cdot\mid z)$};

\node[note,anchor=north,text width=4.05cm,align=center] at (11.70,2.72)
  {The homolog block is discarded, so $z$ is the decoder's only route to the target.};
\node[emph=sLatent,anchor=north,text width=3.9cm,align=center] at (11.70,1.66)
  {A deployment ships one $24\times512$ tensor per target, not a model copy.};
\end{tikzpicture}}
\caption{\textbf{One writable state.} An unlabelled alignment (green) and a laboratory assay (pink)
write the \emph{same} $24\times512$ tensor; every decoder layer reads it through its own two slots;
one frozen decoder both ranks measured variants and decodes new ones. Details in \S\ref{sec:method}.}
\label{fig:interface}
\end{figure}
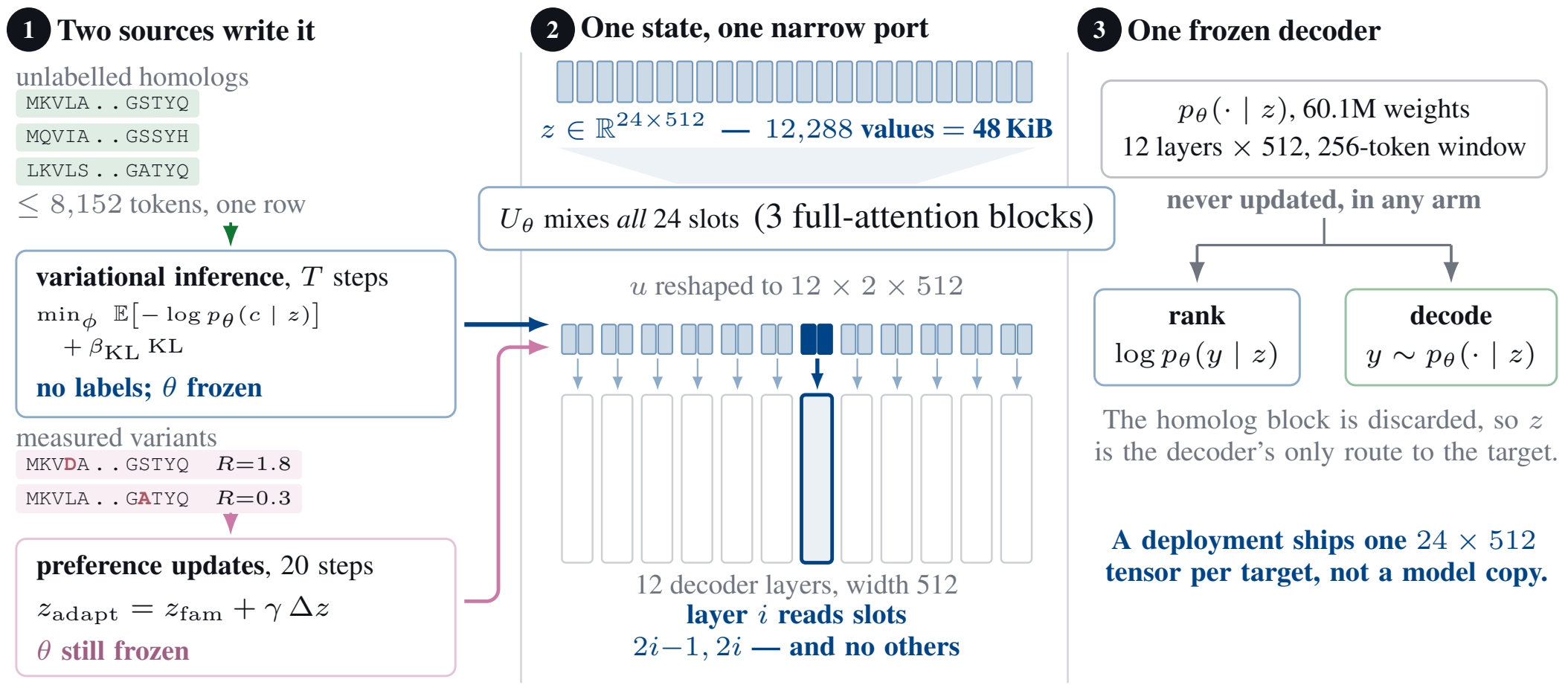

\paragraph{This paper.}
We introduce PROPEL, a 60.1M-parameter latent-variable autoregressive protein
language model that augments sequence modeling with a compact, target-specific
representation of evolutionary information. A global latent conditions every
decoder layer through cross-attention (Figure~\ref{fig:interface}), and
family-packed UniRef50 pretraining encourages it to capture information
shared across homologs rather than memorize individual sequences.
At test time, variational inference optimizes this latent against the frozen
decoder, producing a reusable family representation $\zfam$ without an encoder
or backbone updates. This architecture offers three capabilities:
(i) homologous sequences are compressed into a latent state that can be reused
for efficient variant scoring;
(ii) limited fitness measurements refine the same representation through a
pairwise preference objective, $\zadapt=\zfam+\gamma\dz$; and
(iii) the conditioned autoregressive decoder supports both variant scoring
and sequence generation.
Without fitness labels, PROPEL achieves $.360$ grouped Spearman across
ProteinGym's 217 substitution assays, outperforming the evaluated ProGen
checkpoints with at most 339M parameters while using substantially fewer
pretraining tokens \citep{notin2023proteingym}. This comparison uses different
test-time inputs: PROPEL incorporates homologous context, whereas these ProGen
checkpoints score the query sequence alone.
These results demonstrate the potential of explicit evolutionary latents
to enhance the adaptability and parameter efficiency of autoregressive
protein language models.

\paragraph{Contributions.}
\begin{sloppypar}
\begin{enumerate}[leftmargin=1.6em,itemsep=1pt,topsep=2pt]

\item \textbf{An autoregressive protein language model with an explicit
global evolutionary representation.}
Family-packed pretraining encourages a shared latent to capture
family-level information. In contrast, per-sequence training improves
perplexity with increasing latent capacity while degrading fitness ranking,
highlighting the importance of how the representation is learned
(\S\ref{sec:method-model}).

\item \textbf{Inference-time refinement of evolutionary representations.}
Increasing posterior optimization steps eightfold improves grouped Spearman
from $.2089$ to $.3595$ across 217 ProteinGym substitution assays, with
improvements on 189, without labels or backbone updates
(\S\ref{sec:zeroshot}).

\item \textbf{Data- and parameter-efficient target adaptation.}
At an identical $12{,}288$-value budget, latent adaptation outperforms
weight updates on 7/8 assays. Homologs and fitness measurements provide
complementary information, while near-wild-type supervision transfers
to $822{,}049$ distant variants across all eight evaluated assays
(\S\ref{sec:locus}, \S\ref{sec:transfer}).

\item \textbf{A unified representation for prediction and generation.}
The same latent conditions both variant scoring and autoregressive
generation, enabling directional changes in generated sequences,
validated against wrong-family and shuffled-label controls
(\S\ref{sec:generation}).

\end{enumerate}
\end{sloppypar}

\section{Related work}
\label{sec:related}

\paragraph{Protein language models and evolutionary context.}
Large-scale autoregressive protein language models, including ProGen,
ProGen2, and ProGen3, learn sequence distributions from diverse protein
corpora and support both variant scoring and sequence generation
\citep{madani2023progen,nijkamp2023progen2,bhatnagar2025progen3}.
Masked language models such as ESM-1v and ESM-2 learn transferable
representations that are widely used for protein property prediction
\citep{meier2021esm1v,lin2023esm2}.
A complementary line of work explicitly incorporates evolutionary
information from homologous sequences. MSA Transformer learns
representations from multiple sequence alignments
\citep{rao2021msatransformer}, while PoET and PoET2 use
autoregressive modeling of homologous sequence sets
\citep{truong2023poet,truong2025poet2}.
Tranception combines autoregressive predictions with retrieval from
evolutionary data \citep{notin2022tranception}, and ProFam further
explores homolog-conditioned modeling \citep{wells2025profam}.
For supervised fitness prediction, approaches such as Kermut,
ProteinNPT, and other representation-based methods leverage
pretrained models together with experimental measurements
\citep{groth2024kermut,notin2023proteinnpt,
hsu2022augmented,zhao2024confit}.

\paragraph{Latent-variable models for proteins.}
Latent-variable models provide another approach to modeling protein
sequence variation. DeepSequence introduces a family-specific
variational autoencoder for modeling evolutionary constraints
\citep{riesselman2018deepsequence}, while EVE extends this approach
to evolutionary variant effect prediction
\citep{frazer2021eve}.
More recent work explores latent representations in conjunction with
pretrained protein models. ProT-VAE incorporates a compact variational
latent space into pretrained protein representations
\citep{sevgen2025protvae}, while PLAID uses latent generative modeling
for conditional protein structure generation
\citep{lu2024plaid}.
These approaches illustrate different uses of latent variables,
ranging from family-specific evolutionary modeling to conditional
generation, with differences in their training objectives,
inference procedures, and use of pretrained models.

\paragraph{Parameter-efficient and test-time adaptation.}
Parameter-efficient fine-tuning reduces the cost of adapting large
pretrained models through low-rank updates, adapters, activation
rescaling, or bias tuning
\citep{hu2022lora,houlsby2019adapters,liu2022ia3,
benzaken2022bitfit}.
Prompt and prefix tuning instead introduce trainable continuous
conditioning variables
\citep{li2021prefix,lester2021power}, with P-tuning v2 extending
deep prompt tuning across transformer layers
\citep{liu2022ptuningv2}.
Test-time training and adaptation provide related approaches for
improving models after pretraining
\citep{sun2020ttt,hardt2024ttt}.
In protein modeling, PRIMO combines a frozen ESM-2 backbone with
preference-based adaptation using limited experimental fitness
measurements \citep{teufel2025primo}.
Activation-steering methods offer another form of intervention,
modifying model behavior through directions in representation space
\citep{turner2023actadd,huang2025steeringplm}.

\paragraph{Inference-time latent optimization.}
Variational autoencoders typically use amortized inference to
approximate posterior distributions \citep{kingma2014vae}.
Iterative inference methods instead refine approximate posteriors
through additional optimization
\citep{marino2018iterative,cremer2018suboptimality}, while
latent energy-based models have explored short-run MCMC for
inference and generation
\citep{nijkamp2020shortrun,pang2020latentebm}.
More recently, the Latent Thought Model introduces optimized latent
variables for conditioning autoregressive generation
\citep{kong2025ltm}, and related work investigates latent-space
optimization for molecular generation, planning, and other
design objectives
\citep{kong2023sgds,kong2024molecule,
kong2024latentplan,noh2025lap}.

\paragraph{Preference learning for protein models.}
Preference optimization provides a complementary framework
for adapting generative models to observed preferences or
task-specific objectives.
Direct Preference Optimization (DPO) formulates alignment
through relative likelihoods of preferred and dispreferred
outputs \citep{rafailov2023dpo}.
IRPO incorporates an additional likelihood objective on
preferred outputs, combining relative preference learning
with likelihood-based regularization
\citep{pang2024irpo}.
Preference-based objectives have also been explored for
protein sequence modeling and fitness-guided adaptation
\citep{hawkinshooker2024likelihood,
widatalla2024proteindpo,gordon2025preference}.
ProGen3 applies IRPO to protein fitness alignment,
illustrating how experimental measurements can guide
the adaptation of autoregressive protein generators
\citep{bhatnagar2025progen3}.
These methods establish preference optimization as a
practical approach to incorporating experimental fitness
information into protein language models.

\section{Method}
\label{sec:method}

\subsection{PROPEL: a protein language model whose state is inferred by optimization}
\label{sec:method-model}

Let $x=(x_1,\dots,x_L)$ be an amino-acid sequence over a 32-token vocabulary. PROPEL is a
latent-variable autoregressive language model,
\begin{equation}
\begin{gathered}
p_\theta(x) = \int p(z)\,p_\theta(x\mid z)\,\mathrm{d}z,
\qquad
p(z)=\mathcal{N}\!\left(0,I_{N_z d}\right)\ \text{over}\ \mathrm{vec}(z),\\[2pt]
p_\theta(x\mid z)=\prod_{t=1}^{L} p_\theta\!\left(x_t \mid x_{<t}, z\right),
\end{gathered}
\label{eq:generative}
\end{equation}
with $z\in\mathbb{R}^{N_z\times d}$, $N_z=24$ slots of width $d=512$: $12{,}288$ values. The decoder is 12 pre-norm layers of width 512 with RMSNorm, a SwiGLU feed-forward of hidden width
$1{,}376$, rotary position embeddings, and tied input and output embeddings. Its self-attention is causal and
restricted to a 256-token sliding window, so a residue attends to 256 tokens directly and roughly
$3{,}000$ through composition across depth.

\paragraph{How the latent reaches the decoder.}
The routing is what makes $z$ an interface rather than a prompt. A shared prior network $U_\theta$,
three full-attention blocks over the 24 slots, maps $z$ to $u=U_\theta(z)$, which is reshaped to
$12\times2\times512$ and given learned layer and slot embeddings; decoder layer $i$ cross attends to
its own two slots of $u$ and to no others. Every layer therefore reads the same object through a
fixed, narrow port, the property that later lets one tensor be written by two sources and read by one
unchanged decoder. Because the decoder consumes $u$ rather than $z$, it sees the pushforward
$U_{\theta\#}\mathcal{N}(0,I)$, the structured prior \citet{kong2025ltm} identify as missing, while the
variable we optimize keeps an isotropic prior and a closed-form diagonal Gaussian KL. Of the 60.1M
parameters, 38.0M are decoder self-attention and feed-forward, 12.6M are the twelve cross-attention
blocks that read $z$, and 9.5M are $U_\theta$: the machinery carrying the latent is a third of the
model, not an adapter bolted onto a language model (Appendix~\ref{app:arch}).

\paragraph{Inference is optimization: fast latents, slow weights.}
PROPEL has no encoder and therefore stays within the family of autoregressive language models. The posterior over $z$ is obtained by
\emph{optimizing} a Gaussian variational distribution against the frozen decoder: for a block $c$
we hold $\phi=(\mu,\log\sigma^2)$, set $q_\phi(z)=\mathcal{N}(\mu,\mathrm{diag}(\sigma^2))$, and
minimize the negative ELBO
\begin{equation}
\mathcal{F}(\phi;c,\theta)
= \mathop{\mathbb{E}}_{\epsilon\sim\mathcal{N}(0,I)}
  \!\left[-\log p_\theta\!\left(c \mid \mu+\sigma\odot\epsilon\right)\right]
\;+\;\beta_{\mathrm{KL}}\,\mathrm{KL}\!\left(q_\phi(z)\,\|\,p(z)\right),
\label{eq:elbo}
\end{equation}
whose first term we estimate with a single reparameterized sample and whose second is available in
closed form for diagonal Gaussians. We minimize it by $T$ AdamW steps on $\phi$ alone, with $\theta$ fixed,
and write $\mathrm{Infer}_T(c;\theta)$ for the result.
Pretraining alternates this inner loop over $\phi$ with a slow outer update to $\theta$ on the same
objective, so the decoder is trained from initialization to be conditioned by a state that is itself
the solution of an optimization problem rather than the output of a network. A new target's state is
thus defined by a problem instead of a forward pass. It exists for any target with homologs, and no
decoder weight moves to obtain it. We train at $T=16$ and infer at $T=128$
(\S\ref{sec:zeroshot}).

\paragraph{Pretraining on family-packed homolog blocks.}
What a latent learns to be depends on what it is asked to explain. Asked to explain a single
sequence, a protein latent memorizes residue identity, because the reconstruction saved by encoding a
residue exceeds the KL that encoding it costs and perplexity rewards exactly that, which makes it a
misleading model-selection signal here: in preliminary per-sequence runs validation perplexity improved
monotonically with capacity while fitness ranking degraded. PROPEL is therefore never trained on a
single sequence. Each example is a \emph{family-packed block}: unaligned homologs concatenated into one
2{,}048-token row, built PoET-style \citep{truong2023poet} from a 10M-query DIAMOND search over
UniRef50. Since $12{,}288$ values cannot memorize six or seven sequences at once, what survives
compression is what they share. The backbone is frozen everywhere below except in the
arms labelled \emph{LoRA} or \emph{full weights} (Appendix~\ref{app:arch}).

\paragraph{Why a target should be cheap to write into this state.}
At scoring time that port is the decoder's \emph{only} route to target identity, the homolog block is
consumed once by Eq.~\ref{eq:elbo} and discarded, so writing a target into $z$ changes the
\emph{argument} of a function the weights already decode rather than the function itself. That bounds
the hypothesis class an assay selects from before any label arrives, and is why $532$--$2{,}167$
measured variants are plausible data for it though they are very little for 60.1M weights. A weight
delta of the same size must instead build its own route into the computation, and edits parameters
every family shares.

\subsection{Three operations on one state}
\label{sec:method-ops}
\label{sec:method-write}

Protocol detail for all three operations is in Appendix~\ref{app:details}.

\paragraph{The label-free write.}
Given a target with an MSA we build a homolog block and infer
$\zfam=\mathrm{Infer}_{T}(c_{\mathrm{hom}};\theta)$ at $T=128$ with the backbone frozen, from
ProteinGym's supplied alignments; five prompts at different maximum-identity thresholds give five
states, and a sequence is scored by the mean of its conditional log-likelihood over them. No fitness
label enters. The block is paid for once and then discarded, which means that scoring a variant afterwards is one pass
over its own residues (\S\ref{sec:zeroshot}), and the family is now a tensor, which is what makes the
next operation possible.

\paragraph{The supervised write.}
Let $\{(y_i,R_i)\}$ be measured variants. We introduce one zero-initialized residual
$\dz\in\mathbb{R}^{N_z\times d}$, shared across the five prompts, and set
$\zadapt=\zfam+\gamma\,\dz$ with $p_{\mathrm{ref}}(y)=p_\theta(y\mid\zfam)$ and
$p_{\mathrm{adapt}}(y)=p_\theta(y\mid\zadapt)$. Because the reference is the same frozen decoder at
$\dz=0$, the log-ratio $s(y)=\log p_{\mathrm{adapt}}(y)-\log p_{\mathrm{ref}}(y)$ is exactly the
effect of the write. On blocks of $n$ variants we minimize IRPO
\citep{pang2024irpo,bhatnagar2025progen3} with $\dz$ as the only free variable:
\begin{equation}
\mathcal{L}(\dz)=
\sum_{(i,j)\,:\,R_i>R_j}\log\!\left(1+e^{-\beta\left[s(y_i)-s(y_j)\right]}\right)
\;+\;\frac{\alpha}{\lvert\mathcal{B}^{\star}\rvert}\sum_{i\in\mathcal{B}^{\star}}
  \left(-\frac{\log p_{\mathrm{adapt}}(y_i)}{\lvert y_i\rvert}\right),
\label{eq:irpo}
\end{equation}
where $(i,j)$ ranges over ordered pairs within the block, $\beta$ is the preference temperature, and
$\mathcal{B}^{\star}=\operatorname*{arg\,max}_{i}R_i$ is its set of maximal-reward variants. The first term ranks every
strictly ordered pair; the second anchors the likelihood of the best variants and trades fitness
alignment against retained naturalness. Two operating points, \emph{raw} and \emph{constrained},
differing in $\alpha$, the residual scale $\gamma$, and whether the pair term is reduced by sum or by
mean (Appendix~\ref{app:details}), are declared in advance and selected on near-wild-type training
labels, never re-tuned.

\paragraph{The read by the generator.}
Nothing further is required: the same $p_\theta(\cdot\mid z)$ that ranks variants is the distribution we
decode from, so one write serves both jobs, and a deployment keeps the adapted state itself, one
$24\times512$ tensor per prompt.

\section{Experiments}
\label{sec:experiments}

We evaluate PROPEL along four questions.
First, does the global latent capture family-level evolutionary information
that is useful to an autoregressive protein model?
Second, can that representation be refined at inference time without
modifying the shared decoder?
Third, can the same representation incorporate limited fitness supervision
efficiently and generalize beyond the labelled sequence neighborhood?
Finally, does the latent remain part of the generative model strongly enough
to condition the sequences it produces?

\subsection{Family-level evolutionary representations for autoregressive prediction}
\label{sec:zeroshot}

We first ask whether the global latent provides a useful representation of
family-level evolutionary information. Starting from the same frozen
60.1M-parameter autoregressive decoder, we compare an unconditioned model
($z=0$) with a $24\times512$ latent inferred from homologous sequences.
Neither condition uses fitness labels or updates model parameters, so this
comparison isolates the contribution of the inferred family representation.

With $z=0$, the frozen backbone ranks distant variants at $\rho=.0790$.
Inferring the same 12{,}288 latent values from homologs alone raises
performance to $.3545$ on the eight controlled splits
(Table~\ref{tab:routing}). Across all 217 ProteinGym v1.3 substitution assays,
the same label-free procedure reaches $\mathbf{.360}$ grouped Spearman.

For context, Table~\ref{tab:zeroshot-progen} compares PROPEL with
autoregressive ProGen models scored by sequence likelihood. PROPEL exceeds the
evaluated ProGen checkpoints up to 339M parameters while using substantially
fewer pretraining tokens. This is not an equal-input comparison: PROPEL uses
homologous sequences at test time to infer its family latent, whereas these
ProGen checkpoints score the query sequence alone. We therefore use this
comparison to characterize the effectiveness of the resulting autoregressive
model relative to backbone scale and pretraining budget, rather than as
evidence that PROPEL is a stronger general-purpose fitness predictor.

Specialized homolog-based models are included in the broader comparison in
Appendix~\ref{app:arch}. Like PROPEL, these methods exploit evolutionary
information from homologous sequences, but they differ in how that information
is represented and incorporated into prediction. Our focus here is not to
outperform this class of methods in absolute fitness-prediction accuracy, but
to evaluate whether a compact inferred evolutionary representation can
effectively augment a shared autoregressive protein language model.

\begin{figure}[!t]
\centering
\begin{minipage}{0.53\textwidth}
\centering
\begin{tikzpicture}
\begin{axis}[
  width=\linewidth,height=3.5cm,panel title,
  title={Accuracy rises with read-side compute},
  xmode=log,log basis x={2},
  xlabel={Inference steps $T$ (8{,}152-token context)},
  ylabel={ProteinGym $\rho$ (217 assays)},
  xmin=13.5,xmax=158,ymin=.04,ymax=.375,
  xtick={16,32,64,128},xticklabels={16,32,64,128},
  ytick={.10,.20,.30},yticklabels={.10,.20,.30},
  ymajorgrids,xmajorgrids=false,clip=false]
\addplot[inkPri,densely dashed,line width=.8pt,forget plot]
  coordinates {(13.5,.0597) (158,.0597)};
\node[ann,anchor=south west,inner sep=1pt] at (axis cs:14.2,.0720)
  {no family state ($z{=}0$): .0597};
\addplot[sHomolog,line width=1.5pt,mark=*,mark size=2.6pt,
  mark options={fill=sHomolog,draw=white,line width=.5pt}]
  coordinates {(16,.2089) (32,.2824) (64,.3413) (128,.3595)};
\node[annBold,anchor=east] at (axis cs:155,.2450)
  {$+.151$ from 16 to 128 steps};
\node[ann,anchor=north west] at (axis cs:16.6,.2010) {.2089};
\node[serLab,text=sHomolog,font=\scriptsize\bfseries,anchor=south east]
  at (axis cs:128,.3670) {.3595};
\end{axis}
\end{tikzpicture}
\end{minipage}\hfill
\begin{minipage}{0.43\textwidth}
\caption{\textbf{Inference-time compute is a scaling axis for this model, on frozen weights.}
All 217 ProteinGym substitution assays, scored label-free with PROPEL's checkpoint and the headline
protocol held fixed. Accuracy is monotone in $T$, each doubling buying less than the last ($+.0735$,
$+.0590$, $+.0182$); the end-to-end gain is positive on \textbf{189 of 217 assays} (95\% CI
$[+0.131,+0.171]$) and every doubling excludes zero. The curve ends at $.360$ of
Table~\ref{tab:zeroshot-progen}. Protocol and the companion context sweep: Appendix~\ref{app:details}.}
\label{fig:testtime}
\end{minipage}
\end{figure}
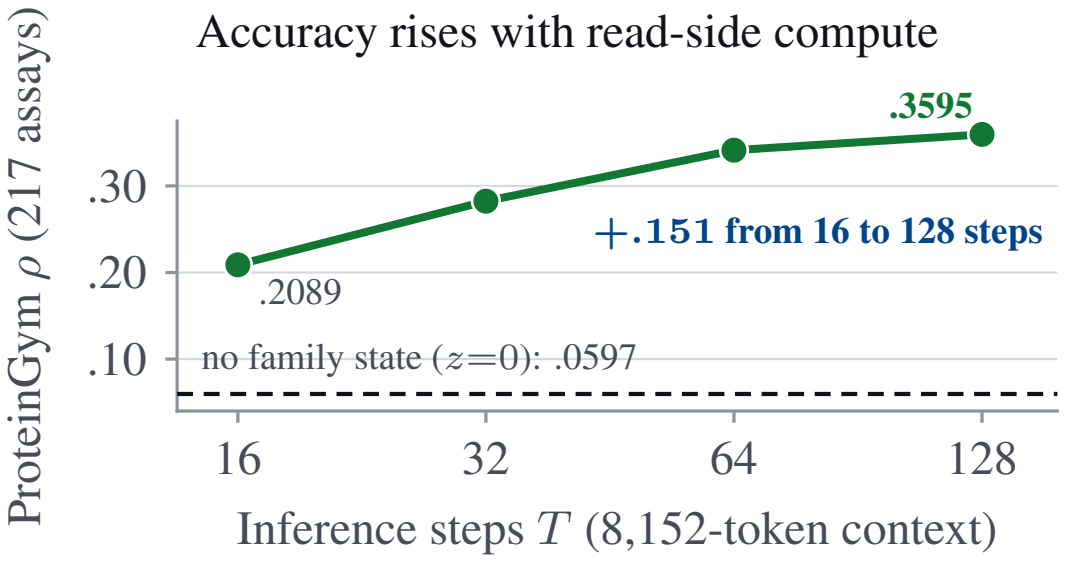

\paragraph{Posterior inference provides a test-time compute axis.}
Because the family representation is obtained through iterative posterior
inference, we next vary only the number of inference steps while holding the
checkpoint, homolog context, and scoring procedure fixed. Increasing posterior
optimization from 16 to 128 steps raises grouped Spearman monotonically from
$.2089$ to $.3595$ across the 217 ProteinGym substitution assays, an
end-to-end gain of $+.1506$ that is positive on 189 of 217 assays
(Figure~\ref{fig:testtime}). Each doubling yields a smaller gain than the
previous one over the range studied. Thus, additional inference compute can
improve the target-specific representation while leaving the shared
autoregressive backbone unchanged.

\paragraph{The latent amortizes homolog conditioning.}
Once inferred, the family representation can be reused across variants rather
than reconstructing the target representation from the homolog block for every
query. With the decoder fixed, each scored residue attends to 258 latent
key--value entries per layer rather than 8{,}408 entries in the homolog
context, corresponding to $32.6\times$ less attention work per scored residue
and $8{,}152\times$ less resident conditioning memory. Under our
implementation, the one-time posterior-inference cost is recovered after
393 scored variants, fewer than any assay in our panel contains (Table~\ref{tab:cost}).

\begin{table}[!t]
\begin{minipage}[t]{0.575\textwidth}
\centering
\caption{\textbf{Zero-shot ProteinGym against the autoregressive generative models PROPEL is directly
comparable to}, official v1.3 grouped Spearman over 217 substitution assays. PROPEL reads a homolog
block while the ProGen checkpoints read only the query, so this compares pretraining budgets. The full
comparison is Table~\ref{tab:zeroshot-full}.}
\label{tab:zeroshot-progen}
\small
\setlength{\tabcolsep}{6pt}
\begin{tabular}{@{}lrrr@{}}
\toprule
Model & Parameters & Pretrain tokens & $\rho$ \\
\midrule
ProGen3-112M & 112M & --- & .282 \\
ProGen2-small & 151M & 175B & .336 \\
ProGen3-339M & 339M & 200B & .347 \\
\textbf{PROPEL (ours)} & \textbf{60M} & \textbf{13.5B} & \textbf{.360} \\
ProGen2-base & 764M & 200B & .378 \\
ProGen2-xlarge & 6.4B & 350B & .391 \\
ProGen3-3B & 3.0B & 500B & .392 \\
\bottomrule
\end{tabular}
\end{minipage}\hfill
\begin{minipage}[t]{0.395\textwidth}
\centering
\caption{\textbf{Complementarity of homolog context and fitness supervision.}
Equal-assay mean $\rho$ on the eight distant-variant test sets when homolog
information and fitness supervision are independently enabled. Each source
improves performance in the absence of the other, and their combination gives
the strongest result.}
\label{tab:routing}
\small
\setlength{\tabcolsep}{7pt}
\begin{tabular}{@{}lcc@{}}
\toprule
 & \multicolumn{2}{c@{}}{Fitness labels} \\
\cmidrule(l){2-3}
Homolog context & absent & present \\
\midrule
absent  & .0790 & .3184 \\
present & .3545 & \textbf{.5182} \\
\bottomrule
\end{tabular}
\end{minipage}
\end{table}

\subsection{Efficient target adaptation through the global representation}
\label{sec:locus}

We next ask whether the same family-level representation can incorporate
experimental information in addition to homologous context. We first
independently enable homolog information and fitness supervision to test whether
the two sources provide complementary information. We then compare adaptation
through the global conditioning representation with a capacity-matched weight
update, holding the backbone, labels, objective, optimization budget, and
number of trainable values fixed.

The two information sources are complementary (Table~\ref{tab:routing}).
Starting from $z=0$, fitness supervision alone raises mean Spearman from
$.0790$ to $.3184$, while homolog inference alone raises it to $.3545$.
Combining homolog inference with fitness adaptation reaches
$\mathbf{.5182}$. Experimental measurements therefore provide information
beyond that already captured from homologous sequences.

Before comparing adaptation mechanisms, we characterize the supervised update
itself. Rescaling the family representation changes the eight-assay mean by
only $+0.0028$, whereas one rank-1 direction recovers 44\% of the full
adaptation gain, indicating that the useful update is predominantly
directional rather than a simple change in magnitude. A pre-declared $\gamma$
provides a tradeoff between fitness and naturalness: our constrained operating
point gives up 21\% of the fitness gain while removing \textbf{74\%} of its
likelihood cost (Appendix~\ref{app:anatomy}).

\paragraph{Parameter-efficient adaptation.}
To test how efficiently the global representation incorporates supervision, we
compare it with a rank-12 LoRA update at the same $12{,}288$-value budget.
Both arms use the same labels, pairwise preference objective, frozen backbone,
and optimization schedule, with each learning rate selected independently on
training labels (Appendix~\ref{app:details}). We additionally vary the
available adaptation capacity to compare how performance scales with the
number of target-specific trainable values.

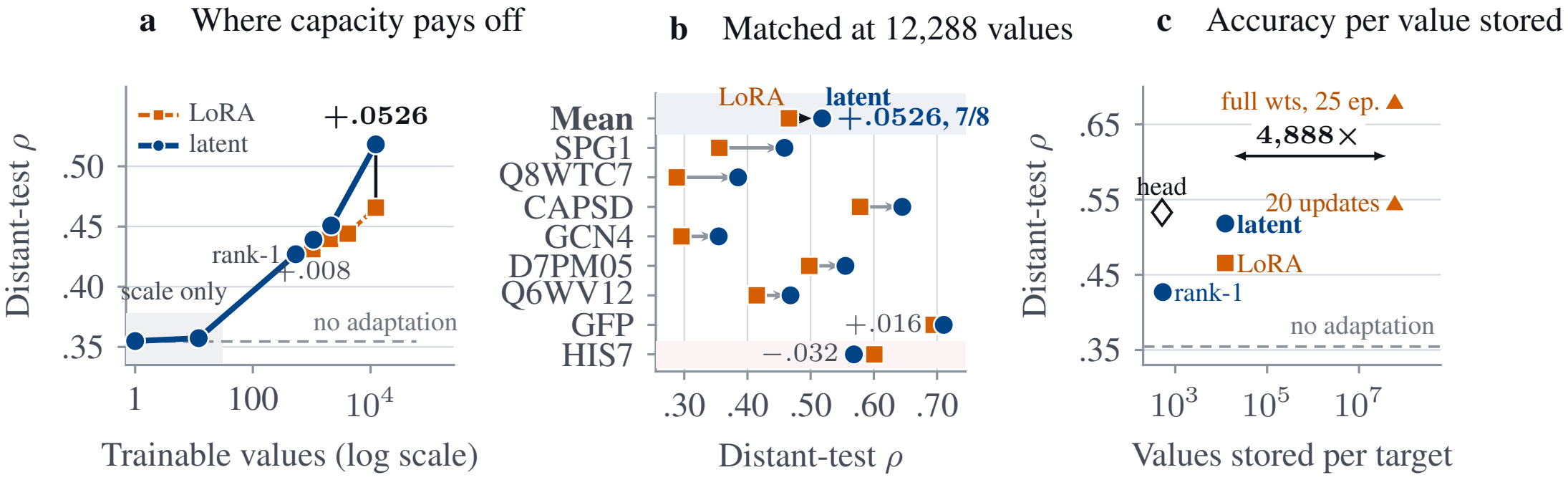
\begin{figure}[!t]
\centering
\begin{subfigure}[t]{0.330\textwidth}
\centering
\makebox[\linewidth]{\begin{tikzpicture}
\begin{axis}[
  width=\linewidth,height=4.15cm,panel title,
  title={\textbf{a}\quad Where capacity pays off},
  xmode=log,log basis x={10},
  xlabel={Trainable values (log scale)},ylabel={Distant-test $\rho$},
  xmin=.7,xmax=2.6e5,ymin=.335,ymax=.566,
  xtick={1,100,10000},
  xticklabels={1,100,$10^4$},
  ytick={.35,.40,.45,.50},yticklabels={.35,.40,.45,.50},
  legend style={at={(0.015,0.985)},anchor=north west,draw=none,fill=none,
                font=\scriptsize,cells={anchor=west},row sep=-2.2pt,inner sep=1pt},
  legend image post style={scale=0.62},
  ymajorgrids,xmajorgrids=false,clip=false]
\path[fill=inkMut!11,draw=none] (axis cs:.7,.336) rectangle (axis cs:30,.378);
\node[ann,anchor=south] at (axis cs:4.6,.3800) {scale only};
\addplot[sBase,densely dashed,line width=.7pt,forget plot]
  coordinates {(.7,.3545) (6e4,.3545)};
\node[annMut,anchor=south west,fill=white,inner sep=1pt]
  at (axis cs:900,.3555) {no adaptation};
\addplot[sWeight,line width=1.1pt,densely dashdotted,mark=square*,mark size=2.4pt,
  mark options={solid,fill=sWeight,draw=white,line width=.5pt}]
  coordinates {(1024,.4312) (2048,.4397) (4096,.4441) (12288,.4657)};
\addlegendentry{LoRA}
\addplot[sLatent,line width=1.5pt,mark=*,mark size=2.6pt,
  mark options={fill=sLatent,draw=white,line width=.5pt}]
  coordinates {(1,.3549) (12,.3573) (536,.4270) (1072,.4390)
               (2144,.4508) (12288,.5182)};
\addlegendentry{latent}
\node[ann,anchor=east,inner sep=2pt] at (axis cs:430,.4272) {rank-1};
\draw[inkSec,line width=.7pt,{Bar[width=3.2pt]}-{Bar[width=3.2pt]}]
  (axis cs:1024,.4312) -- (axis cs:1024,.4390);
\node[ann,text=inkSec,anchor=north,inner sep=1.6pt] at (axis cs:1024,.4268) {$+.008$};
\draw[inkPri,line width=.85pt,{Bar[width=4.5pt]}-{Bar[width=4.5pt]}]
  (axis cs:12288,.4672) -- (axis cs:12288,.5167);
\node[annBold,text=inkPri,anchor=south,inner sep=2.5pt]
  at (axis cs:12288,.5230) {$+.0526$};
\end{axis}
\end{tikzpicture}}
\end{subfigure}
\hfill
\begin{subfigure}[t]{0.318\textwidth}
\centering
\makebox[\linewidth]{\begin{tikzpicture}
\begin{axis}[
  width=\linewidth,height=4.15cm,panel title,
  title={\textbf{b}\quad Matched at 12{,}288 values},
  xlabel={Distant-test $\rho$},
  xmin=.255,xmax=.745,ymin=.42,ymax=9.85,
  xtick={.3,.4,.5,.6,.7},xticklabels={.30,.40,.50,.60,.70},
  ytick={1,2,3,4,5,6,7,8,9},
  yticklabels={HIS7,GFP,Q6WV12,D7PM05,GCN4,CAPSD,Q8WTC7,SPG1,\textbf{Mean}},
  xmajorgrids,ymajorgrids=false,clip=false]
\path[fill=panelBg,draw=none] (axis cs:.255,8.45) rectangle (axis cs:.745,9.85);
\path[fill=divNeg!8,draw=none] (axis cs:.255,.55) rectangle (axis cs:.745,1.45);
\draw[divNeg,line width=.9pt,line cap=round,shorten >=1.4pt,shorten <=1.2pt,
   -{Stealth[length=3.2pt,width=2.6pt]}]
  (axis cs:.60078,1)--(axis cs:.5684,1);
\draw[sBase,line width=.9pt,line cap=round,shorten >=1.4pt,shorten <=1.2pt,
   -{Stealth[length=3.2pt,width=2.6pt]}]
  (axis cs:.69465,2)--(axis cs:.7106,2);
\draw[sBase,line width=.9pt,line cap=round,shorten >=1.4pt,shorten <=1.2pt,
   -{Stealth[length=3.2pt,width=2.6pt]}]
  (axis cs:.41474,3)--(axis cs:.4681,3);
\draw[sBase,line width=.9pt,line cap=round,shorten >=1.4pt,shorten <=1.2pt,
   -{Stealth[length=3.2pt,width=2.6pt]}]
  (axis cs:.49787,4)--(axis cs:.5551,4);
\draw[sBase,line width=.9pt,line cap=round,shorten >=1.4pt,shorten <=1.2pt,
   -{Stealth[length=3.2pt,width=2.6pt]}]
  (axis cs:.29552,5)--(axis cs:.3545,5);
\draw[sBase,line width=.9pt,line cap=round,shorten >=1.4pt,shorten <=1.2pt,
   -{Stealth[length=3.2pt,width=2.6pt]}]
  (axis cs:.57818,6)--(axis cs:.6450,6);
\draw[sBase,line width=.9pt,line cap=round,shorten >=1.4pt,shorten <=1.2pt,
   -{Stealth[length=3.2pt,width=2.6pt]}]
  (axis cs:.28817,7)--(axis cs:.3852,7);
\draw[sBase,line width=.9pt,line cap=round,shorten >=1.4pt,shorten <=1.2pt,
   -{Stealth[length=3.2pt,width=2.6pt]}]
  (axis cs:.35536,8)--(axis cs:.4586,8);
\draw[inkPri,line width=1.4pt,line cap=round,shorten >=2.8pt,shorten <=2.4pt,
   -{Stealth[length=3.6pt,width=3.0pt]}]
  (axis cs:.4657,9)--(axis cs:.5182,9);
\addplot[only marks,mark=square*,mark size=2.4pt,
  mark options={fill=sWeight,draw=white,line width=.5pt}] coordinates {
  (.60078,1) (.69465,2) (.41474,3) (.49787,4) (.29552,5)
  (.57818,6) (.28817,7) (.35536,8) (.4657,9)};
\addplot[only marks,mark=*,mark size=2.6pt,
  mark options={fill=sLatent,draw=white,line width=.5pt}] coordinates {
  (.5684,1) (.7106,2) (.4681,3) (.5551,4) (.3545,5)
  (.6450,6) (.3852,7) (.4586,8) (.5182,9)};
\node[serLab,text=sWeightTx,anchor=south east] at (axis cs:.4700,9.22) {LoRA};
\node[serLab,text=sLatent,font=\scriptsize\bfseries,anchor=south west]
  at (axis cs:.5140,9.22) {latent};
\node[annBold,anchor=west] at (axis cs:.5330,9) {$+.0526$, 7/8};
\node[ann,anchor=east] at (axis cs:.5530,1) {$-.032$};
\node[ann,anchor=east] at (axis cs:.6850,2) {$+.016$};
\end{axis}
\end{tikzpicture}}
\end{subfigure}
\hfill
\begin{subfigure}[t]{0.310\textwidth}
\centering
\makebox[\linewidth]{\begin{tikzpicture}
\begin{axis}[
  width=\linewidth,height=4.15cm,panel title,
  title={\textbf{c}\quad Accuracy per value stored},
  xmode=log,log basis x={10},
  xlabel={Values stored per target},ylabel={Distant-test $\rho$},
  xmin=200,xmax=6e8,ymin=.33,ymax=.70,
  xtick={1e3,1e5,1e7},
  xticklabels={$10^3$,$10^5$,$10^7$},
  ytick={.35,.45,.55,.65},yticklabels={.35,.45,.55,.65},
  ymajorgrids,xmajorgrids=false,clip=false]
\addplot[sBase,densely dashed,line width=.7pt,forget plot]
  coordinates {(200,.3545) (6e8,.3545)};
\addplot[only marks,mark=square*,mark size=2.4pt,
  mark options={fill=sWeight,draw=white,line width=.5pt}] coordinates {(12288,.4657)};
\addplot[only marks,mark=triangle*,mark size=3.2pt,
  mark options={fill=sWeight,draw=white,line width=.5pt}]
  coordinates {(60.1e6,.5427) (60.1e6,.6776)};
\addplot[only marks,mark=*,mark size=2.6pt,
  mark options={fill=sLatent,draw=white,line width=.5pt}]
  coordinates {(536,.4270) (12288,.5182)};
\addplot[only marks,mark=diamond*,mark size=3.4pt,
  mark options={fill=white,draw=inkPri,line width=.7pt}] coordinates {(515,.5329)};
\node[serLab,text=inkPri,anchor=south,font=\scriptsize] at (axis cs:515,.5470)
  {head};
\node[annMut,anchor=south] at (axis cs:1.2e7,.3565) {no adaptation};
\node[serLab,text=sLatent,font=\scriptsize\bfseries,anchor=west]
  at (axis cs:16000,.5182) {latent};
\node[serLab,text=sWeightTx,anchor=west] at (axis cs:16000,.4657) {LoRA};
\node[serLab,text=sLatent,anchor=west] at (axis cs:700,.4270) {rank-1};

\node[serLab,text=sWeightTx,anchor=east] at (axis cs:4.0e7,.6776) {full wts, 25 ep.};
\node[serLab,text=sWeightTx,anchor=east] at (axis cs:4.0e7,.5427) {20 updates};
\draw[inkPri,line width=.7pt,shorten >=2pt,shorten <=2pt,
      {Latex[length=3.4pt]}-{Latex[length=3.4pt]}]
  (axis cs:12288,.6080) -- (axis cs:60.1e6,.6080);
\node[annBold,text=inkPri,anchor=south,fill=white,inner sep=1pt]
  at (axis cs:8.0e5,.6115) {$4{,}888\times$};
\end{axis}
\end{tikzpicture}}
\end{subfigure}
\caption{\textbf{Parameter-efficient adaptation through the global conditioning
representation.} Both arms share the frozen backbone, labels, objective, and
optimization budget, with each arm's learning rate selected on training labels
alone. (a) Equal-assay mean over the eight distant-variant test sets against
trainable values; the marked gap grows from $+.008$ near $1{,}000$ values to
$+.0526$ at $12{,}288$. (b) At the exact match, latent adaptation improves
mean Spearman by $+0.0526$ over LoRA (95\% CI $[+0.023,+0.079]$), with gains
on 7/8 assays.  (c) Accuracy against what a deployment must
\emph{store} per target; marker shape denotes a state, low-rank weight delta,
full model copy, or supervised head.}
\label{fig:locus}
\end{figure}

At the exact match, latent adaptation reaches $.5182$, compared with $.4657$
for LoRA, a mean difference of $\mathbf{+0.0526}$ on \textbf{7/8} assays
(95\% CI $[+0.023,+0.079]$; Figure~\ref{fig:locus},
Table~\ref{tab:adapt}). Across the upper part of the capacity sweep, the LoRA
update gains $+0.0136$ per doubling, compared with $+0.0268$ for latent
adaptation. The same ordering holds at our constrained operating point
(Table~\ref{tab:adapt}, Appendix~\ref{app:limitations}). Within the range
studied, the global conditioning representation therefore provides an
effective parameter-efficient interface for target adaptation.

\paragraph{Additional low-label LoRA controls.}
\label{sec:low-label-controls}
With 128 available labels per assay and 100 updates, latent refinement reaches
$.4538$, versus $.3969$ for rank-1 LoRA across all 12 layers and $.4215$ for
final-layer rank-12 LoRA, each adapting $12{,}288$ values on the same PROPEL
backbone and inferred family states. Across three label-subset and optimizer-order
seeds, the paired gains are $+.0569$ (95\% CI $[+.0194,+.0997]$) and
$+.0323$ ($[+.0190,+.0478]$), respectively; both remain positive under
equal-family weighting. ProGen3-339M LoRA reaches $.3679$, giving a paired
gain of $+.0859$ ($[+.0389,+.1374]$) for PROPEL. That external comparison uses
query-only input, bidirectional scoring, and 139,264 adapted values for ProGen3,
while PROPEL uses five homolog-conditioned states and 12,288 adapted values.
These results extend the positive LoRA comparison to the stated low-label
setting; their validation-selected, sampled-test protocol is separate from
the original full-label $.5182$ result (Appendix~\ref{app:details}).

\paragraph{Is the effect specific to the latent parameterization?}
The comparison with LoRA leaves open whether the gain arises from the
latent-variable machinery itself---the isotropic prior, closed-form KL, and
learned transport $U_\theta$---or from the compact conditioning interface
through which target-specific information enters the decoder. We therefore
optimize $\Delta u$ directly in activation space,
$u=U_\theta(\zfam)+\gamma\Delta u$, using the same $12{,}288$ values at the
same twelve sites under the same objective, labels, budget, and frozen
backbone, differing only in that the update does not pass through the
transport and carries no prior.

Direct activation-space adaptation reaches $.5243$, compared with $.5182$ for
latent adaptation: a paired difference of $-0.0061$ whose interval spans zero.
By contrast, the latent--LoRA difference is $+0.0526$ with an interval
excluding zero. This ablation suggests that the supervised adaptation benefit
is associated primarily with the compact target-specific conditioning
interface rather than with a particular latent coordinate system. The
variational parameterization remains important for constructing that
representation from homologs and for the inference-time refinement studied in
\S\ref{sec:zeroshot}.

\begin{table}[!t]
\centering
\caption{\textbf{Controlled adaptation on the eight near-wild-type splits.}
$\Delta\rho$ is ours minus the comparison row, so positive favours the latent.
The upper block controls capacity, labels, objective, backbone, and
optimization budget; the lower block provides reference points using different
adaptation objects or budgets. Intervals are the locked seed-1337 paired assay
bootstrap, and one excluding zero is the only verdict we assert.}
\label{tab:adapt}
\scriptsize
\setlength{\tabcolsep}{5pt}
\begin{tabular}{@{}lrrrlr@{}}
\toprule\addlinespace[1pt]
Method & Trainable & $\rho$ & $\Delta\rho$ (ours $-$ row) & 95\% CI & Wins \\
\midrule
\multicolumn{6}{@{}l}{\emph{Capacity-, label-, objective- and backbone-matched}}\\
No adaptation ($\zfam$ only) & 0 & .3545 & $+.1637$ & $[+.084,+.274]$ & 8/8 \\
Rank-12 LoRA (weight delta) & 12{,}288 & .4657 & $\mathbf{+.0526}$
  & $\mathbf{[+.023,+.079]}$ & \textbf{7/8} \\
\quad \emph{same row}, constrained latent & & & $+.0186$ & $[-.003,+.039]$ & 5/8 \\
\textbf{Latent state, constrained} & \textbf{12{,}288} & \textbf{.4843} & --- & --- & --- \\
Prefix $\Delta u$ (activation space) & 12{,}288 & .5243 & $-.0061$ & $[-.015,+.007]$ & 2/8 \\
\textbf{Latent state, raw (ours)} & \textbf{12{,}288} & \textbf{.5182} & --- & --- & --- \\
\midrule
\multicolumn{6}{@{}l}{\emph{Different update target; not capacity-matched}}\\
Supervised head (EOS ridge / LLR residual) & 515 & .4995 / .5329 & $+.0187$ / $-.0147$
  & $[-.070,+.099]$ & 5/8, 4/8 \\
Full weights, 20 updates & 60.1M & .5427 & $-.0245$ & $[-.053,+.006]$ & 2/8 \\
Full weights, 25 epochs & 60.1M & .6776 & $-.1594$ & $[-.280,-.048]$ & 1/8 \\
\addlinespace[1pt]\bottomrule
\end{tabular}
\end{table}

\subsection{Generalization from limited fitness supervision}
\label{sec:transfer}

We next ask whether supervision confined to a local region of sequence space
can improve predictions beyond the labelled neighborhood. The ProGen3 splits
provide a controlled setting for this question: adaptation uses only
near-wild-type variants, while all more distant variants remain held out for
evaluation. Across the eight assays, this gives 9{,}554 labelled adaptation
examples and 822{,}049 test variants spanning 2--44 substitutions.

Refining the homolog-derived latent with near-wild-type fitness measurements
raises the equal-assay mean from $.3545$ to \textbf{.5182} on the distant
variants, positive on \textbf{8/8 assays}
(Table~\ref{tab:adapt}), with reseeding the optimizer worth less than $.007$
(Appendix~\ref{app:details}). Removing SPG1 and CAPSD, the two assays whose
``distant'' sets are combinatorial rather than positional, the remaining six
still rise from $.4136$ to $.5070$, $\mathbf{+0.0934}$ on
\textbf{6/6}. Thus, limited local supervision refines the family
representation in a way that remains useful over a substantially broader
sequence neighborhood.

\paragraph{Adaptation efficiency and backbone capacity.}
The controlled comparisons above characterize how efficiently the global
representation can incorporate supervision. We additionally test whether the
60.1M autoregressive backbone itself limits supervised performance. On the same
backbone, increasing the optimization budget raises $\rho$ to $.5427$ after
20 full-weight updates and $.6776$ at the 25-epoch ProGen3 budget, while a
515-value log-likelihood-ratio head reaches $.5329$
(Table~\ref{tab:adapt}).

Table~\ref{tab:external} places these results alongside published methods on
the same eight splits. Under the matched 25-epoch full-weight IRPO protocol,
PROPEL's 60.1M backbone reaches $\mathbf{.6776}$, compared with
approximately $.574$ for ProGen3-339M and $.673$ for ProGen3-46B
\citep{bhatnagar2025progen3}. PROPEL additionally uses homologous context, so
we interpret this comparison as evidence that the small family-packed
autoregressive backbone remains a strong substrate when the adaptation budget
is increased, rather than as the primary efficiency claim of the paper.

\begin{table}[!t]
\centering
\caption{\textbf{Supervised results on the same eight near-wild-type splits,
sorted by $\rho$.} Rows differ in target inputs, adaptation mechanism, and
backbone scale. The three full-weight IRPO rows share the objective, splits,
and 25-epoch optimization budget
\citep[their Table~6]{bhatnagar2025progen3}. Additional comparison details
are given in Appendix~\ref{app:external-notes}.}
\label{tab:external}
\small
\setlength{\tabcolsep}{4pt}
\begin{tabular}{@{}llllr@{}}
\toprule
Method & Target inputs & Adapts by & Per-target state & $\rho$ \\
\midrule
LoRA-IRPO, rank 12 (ours) & homolog block & weight delta & 48\,KiB & .4657 \\
\textbf{Latent-IRPO (ours)} & \textbf{homolog block} & \textbf{state} & \textbf{48\,KiB} & \textbf{.5182} \\
Full-weight IRPO, 20 updates (ours) & homolog block & all weights & 229\,MiB & .5427 \\
ProGen3-339M IRPO & query only & all weights & 1.26\,GiB & $\approx$.574 \\
KERMUT \citep{groth2024kermut} & query + structure & GP on features & --- & .628 \\
ProGen3-46B IRPO & query only & all weights & 171\,GiB & .673 \\
\textbf{Full-weight IRPO, 25 epochs (ours)} & \textbf{homolog block} & \textbf{all weights}
  & \textbf{229\,MiB} & \textbf{.6776} \\
ConFit \citep{zhao2024confit} & query only & all weights & model copy & .679 \\
\bottomrule
\end{tabular}
\end{table}

\subsection{The evolutionary representation conditions sequence generation}
\label{sec:generation}

Fitness prediction alone does not establish that the inferred family
representation is integrated into the autoregressive generative model. A
representation could improve variant ranking while exerting little influence
on the model's output distribution. We therefore test whether conditioning
changes both the probability assigned to measured variants and sequences
sampled directly from the frozen decoder. Shuffled-label and wrong-family
states provide controls for changes unrelated to the target information
encoded by the latent.

We first read the conditioned decoder as a distribution over each assay's
measured library, $q_z(v)\propto p(v\mid z)$. Fitness adaptation places
\textbf{.4597} of the probability mass in the top fitness decile,
$4.6\times$ a random ranking, or $.3825$ excluding SPG1
(Figure~\ref{fig:generation}a). Applying the identical pipeline with shuffled
fitness labels reaches only $.1812$
(Table~\ref{tab:steer}, Appendix~\ref{app:limitations}), showing that the
probability shift tracks the information contained in the measurements.

Conditioning also changes the sequences themselves, not only the ranking of a
fixed library. Scoring 500 decoded proposals per assay per condition with a
five-model ESM-1v ensemble \citep{meier2021esm1v}, family-conditioned
proposals outperform unconditioned ones at every mutation budget for which we
have intervals, with the advantage growing from $+0.64$ at $m=2$ to $+1.62$
at $m=5$ (Figure~\ref{fig:generation}b).

The effect is also visible directly in sequence composition. Composition KL
to the natural family is $.1416$ under $z=0$; the target family representation
reduces it to $\mathbf{.0360}$, whereas a \emph{wrong}-family representation
moves it in the opposite direction to $.1748$. The same substitution reverses
the sign of the decoder's own family preference
(Table~\ref{tab:competence}). Together, these results show that the
family-level representation is not merely an auxiliary feature for variant
ranking: it participates directly in the autoregressive model's output
distribution and provides target-specific conditioning for generation
(Appendix~\ref{app:limitations}).

\section{Conclusion}
\label{sec:conclusion}

We introduced PROPEL, an autoregressive protein language model that separates family-level
evolutionary information from token-level sequence computation through a compact global latent.
Family-packed pretraining and iterative posterior inference provide a reusable representation of
homologous context, whose refinement at inference time improves fitness prediction without
updating the backbone. Limited experimental measurements can further adapt the same representation,
improving prediction on distant variants and outperforming a capacity-matched LoRA update at the
raw operating point. The comparable performance of direct activation-space adaptation suggests
that the compact conditioning interface is central to the supervised adaptation benefit, while
variational inference provides a mechanism for constructing the representation from homologs.
The same representation also conditions autoregressive generation, although improved experimental
fitness of newly generated sequences remains to be established. Together, these findings highlight
the potential of optimizable global representations for integrating new information into a shared
generative model without modifying its parameters.

\FloatBarrier

\subsection*{AI use statement}

We used generative AI tools to help implement methods, write code, interpret results, draft parts of
this paper, and improve its readability. We did not use them to develop theoretical models or
conceptual frameworks, propose or refine hypotheses, design experiments, advise on methodology,
translate text, or clean or reformat datasets. Synthetic data generation, mathematical claims and
proofs, and qualitative analysis were not applicable to this work. The authors tested AI-assisted
code, checked all reported numbers against runs we conducted, reviewed AI-assisted text and
interpretations against our results, and verified every reference against its original source. We
take responsibility for the final paper, including content produced with the help of generative AI.

\bibliographystyle{iclr2027_conference}
\setlength{\bibsep}{2pt plus 1pt minus 1pt}
\bibliography{references}

\appendix

\section{Extended related work}
\label{app:related}

\paragraph{Protein language models.}
Autoregressive models learn a distribution over sequences and score variants by likelihood
\citep{madani2023progen,nijkamp2023progen2,bhatnagar2025progen3,hesslow2022rita,ferruz2022protgpt2};
masked models do the same with pseudo-likelihood
\citep{rives2021esm1b,lin2023esm2,meier2021esm1v,elnaggar2022prottrans,fournier2024amplify}. In
both cases a family's information is distributed across parameters shared with every other family.

\paragraph{Homolog conditioning.}
MSA Transformer attends over aligned sets \citep{rao2021msatransformer}; PoET and PoET-2 treat a
family as a sequence of sequences \citep{truong2023poet,truong2025poet2}; ProFam trains on packed
homolog sets, the closest architectural relative to our pretraining
\citep{wells2025profam}; Tranception and Protriever add retrieval
\citep{notin2022tranception,notin2022trancepteve,weitzman2025protriever}; EVE, DeepSequence and
EVmutation fit per-family models
\citep{frazer2021eve,riesselman2018deepsequence,hopf2017evmutation}; GEMME uses evolutionary
conservation directly \citep{laine2019gemme}. Their cost is paid per scored sequence and their
context is not differentiable. ProT-VAE places a small family latent between frozen transformer
blocks \citep{sevgen2025protvae} and is wet-lab validated, but that latent comes from a
per-family encoder rather than test-time optimization against a shared decoder.

\paragraph{Supervised fitness prediction.}
Gaussian-process kernels over embeddings \citep{groth2024kermut}, non-parametric transformers over
labelled neighbours \citep{notin2023proteinnpt}, ridge on augmented density features
\citep{hsu2022augmented}, supervised residue networks \citep{luo2021ecnet} and contrastive low-$N$
objectives \citep{zhao2024confit} all fit a predictor beside a frozen representation.

\paragraph{Parameter-efficient adaptation and steering.}
LoRA \citep{hu2022lora}, adapters \citep{houlsby2019adapters}, $\mathrm{(IA)}^3$
\citep{liu2022ia3} and BitFit \citep{benzaken2022bitfit} keep the update in weight space; see
\citet{lialin2023scalingdown} for a survey. Prefix and prompt tuning
\citep{li2021prefix,lester2021power,liu2022ptuningv2} optimize activations. Test-time training
adapts on the instance at hand \citep{sun2020ttt,hardt2024ttt}, and PRIMO brings it to this
benchmark \citep{teufel2025primo}. Activation addition edits hidden states without optimization
\citep{turner2023actadd}, including for protein models \citep{huang2025steeringplm}.

\paragraph{Generation with latent or structural conditioning.}
PLAID generates all-atom structure from sequence-only training \citep{lu2024plaid}; ProteinMPNN and
RFdiffusion condition on structure \citep{dauparas2022proteinmpnn,watson2023rfdiffusion}; ESM3
generates across tracks \citep{hayes2025esm3}. None exposes a small per-target state written by
both an alignment and an assay.

\section{Architecture, data, and the full label-free protocol}
\label{app:arch}

\paragraph{Backbone.}
12 pre-norm layers, width 512, 8 heads, SwiGLU hidden dimension 1376, RMSNorm ($\epsilon=10^{-5}$),
rotary position embeddings, tied embedding/unembedding, GPT-2 scaled residual initialization
($\sigma=0.02/\sqrt{2L}$), dropout 0, 32-token vocabulary (20 canonical amino acids plus
\texttt{BOS}/\texttt{EOS}/\texttt{PAD}/\texttt{UNK} and rare-residue codes). Sliding-window causal
self-attention with window 256. $N_z=24$ latent slots, two per layer, with learned layer and slot
embeddings and rotary positions strided over \texttt{max\_seq\_len}. The prior network $U_\theta$
is three full-attention transformer blocks over the 24 slots with no rotary embedding. Parameter
counts: 37{,}965{,}312 in decoder self-attention and feed-forward blocks, 12{,}589{,}056 in the
twelve cross-attention modules, 9{,}489{,}920 in $U_\theta$, 32{,}768 tied embedding values;
$60{,}077{,}056$ total.

\paragraph{Corpus.}
PoET-style blocks from a DIAMOND search of 10M UniRef50 queries against the full database. Greedy
best-fit packing to a 2{,}048-token budget; homolog $h$ sampled with weight
$\mathrm{bits}(h)^{\beta}/(c+\mathrm{appearances}(h))^{\alpha}$ at $\alpha=\beta=c=1$; per-protein
appearance cap $K=10$; singletons dropped; seed 1337. Result: 6{,}120{,}136 blocks over
18{,}054{,}482 distinct accessions, 11{,}993{,}195{,}285 non-padding tokens at a 95.685\% fill
ratio, 200 shards, 5{,}949{,}807 training and 170{,}329 validation blocks. 3{,}850{,}193 candidate
rows were dropped so that training and validation shards share no sequence identifier.

\paragraph{Pretraining.}
Outer loop: AdamW, learning rate $10^{-4}$, $\beta=(0.9,0.95)$, weight decay $0.1$, gradient
clipping 1.0, 1{,}000 warmup iterations, cosine decay to $10^{-5}$, bfloat16 autocast, 6-way data
parallel at a global batch of $6\times64\times3=1152$ blocks. Inner loop: AdamW on
$(\mu,\log\sigma^2)$, $T=16$ steps, constant inner learning rate $0.3$,
$\mu\!\leftarrow\!z_{\text{prev}}$ (persistent per example),
$\log\sigma^2\!\leftarrow\!-5+0.1\cdot\mathcal{N}(0,1)$, one noise draw reused across the $T$
steps, $\beta_{\mathrm{KL}}=1$. 6{,}000 iterations process $1.354\times10^{10}$ non-padding tokens,
1.16 epochs. (The checkpoint's \texttt{total\_trained\_tokens} field records $2{,}256{,}096{,}581$,
the count on one of the six data-parallel ranks; the global figure is six times that.) Checkpoint
\texttt{ckpt\_6000.pt}, SHA1 \texttt{6bc0cc93\ldots a95614}, \texttt{per\_layer} latent
architecture, held-out reconstruction cross-entropy 1.99 nats per token under a 32-step posterior;
as in \citet{kong2025ltm} this is a conditional quantity and is not comparable to the marginal
perplexity of a model without a latent.

\paragraph{Test-time label-free write.}
$z_0=0.01\cdot\mathcal{N}(0,I)$ at generator seed 1337; $T=128$ AdamW steps at inner learning rate
$0.34$ with cosine decay to one tenth; $\beta_{\mathrm{KL}}$ at its pretraining value.
ProteinGym v1.3 is aggregated by the official procedure: the per-assay Spearman is averaged within
each (UniProt ID, functional category) group, then within each of the five functional categories,
then unweighted across the five. This is not the arithmetic mean over the 217 assays, which is
.36047.

\begin{table}[!t]
\centering
\caption{\textbf{Where the label-free read sits on ProteinGym v1.3.} Official grouped Spearman
with the benchmark's own bootstrap standard error, from the v1.3 summary file
\citep{notin2023proteingym}. Target information differs across blocks and this is \emph{not} an
information-matched ranking: our model and the alignment blocks read homologs, the generative and
encoder blocks read only the query. The row that matters most for reading this paper is
Site-Independent---a first-order position-specific frequency profile built from the same
alignments we sample from---which our score does not separate from. Our per-category scores are
Expression .399, Stability .375, Activity .366, OrganismalFitness .337, Binding .323; the flat
217-assay mean is .36047, which is not the official statistic.}
\label{tab:zeroshot-full}
\small
\setlength{\tabcolsep}{4.5pt}
\begin{tabular}{@{}lrrlr@{}}
\toprule
Model & Parameters & Pretrain tokens & Target information & $\rho$ \\
\midrule
\multicolumn{5}{@{}l}{\emph{Alignment profile and per-family models}}\\
Site-Independent & --- & --- & homologs & .359 \\
EVmutation & per family & --- & homologs & .395 \\
EVE (ensemble) & per family & --- & homologs & .439 \\
GEMME & --- & --- & homologs & .455 \\
\midrule
\multicolumn{5}{@{}l}{\emph{Autoregressive generative models}}\\
ProGen3-112M & 112M & --- & query sequence & .282 \\
ProGen2-small & 151M & 175B & query sequence & .336 \\
ProGen3-339M & 339M & 200B & query sequence & .347 \\
\textbf{PROPEL (ours)} & \textbf{60M} & \textbf{13.5B} & \textbf{homolog block} & \textbf{.360} \\
ProGen2-base & 764M & 200B & query sequence & .378 \\
ProGen2-xlarge & 6.4B & 350B & query sequence & .391 \\
ProGen3-3B & 3.0B & 500B & query sequence & .392 \\
\midrule
\multicolumn{5}{@{}l}{\emph{Masked / encoder models}}\\
ESM-2 & 35M & --- & query sequence & .321 \\
ESM-2 & 650M & --- & query sequence & .414 \\
\midrule
\multicolumn{5}{@{}l}{\emph{Homolog-conditioned and retrieval models}}\\
MSA Transformer (ens.) & 100M & --- & homologs & .432 \\
TranceptEVE-L & --- & --- & query + homologs & .456 \\
PoET & 200M & --- & homologs & .470 \\
Protriever & --- & --- & query + retrieved & .479 \\
\midrule
\multicolumn{5}{@{}l}{\emph{Current v1.3 leaders, for scale}}\\
ESCOTT & --- & --- & structure + homologs & .476 \\
ProSST ($K{=}2048$) & --- & --- & query + structure & .507 \\
VenusREM & --- & --- & structure + homologs & .518 \\
AIDO Protein-RAG & 16B & --- & structure + homologs & .518 \\
\bottomrule
\end{tabular}
\end{table}

\paragraph{Where the label-free read sits.}
Table~\ref{tab:zeroshot-full} places our $.360$ against the official v1.3 summary. The row that
matters most is Site-Independent at $.359\pm.012$: a first-order position-specific frequency
profile built from the same alignments we sample from, which our score does not separate from. Two
homolog-conditioned models published after our comparison set was fixed are also above us:
ProFam-1 (251M, packed homolog sets) at $.47$ and PoET-2 (182M)
\citep{wells2025profam,truong2025poet2}.

\section{Experimental details}
\label{app:details}

\paragraph{Backbone and label-free write.}
The decoder has 12 layers of width 512 (60.1M parameters) with 256-token sliding-window
attention and $N_z=24$ latent slots, two per layer, injected by cross-attention. Pretraining
processes $1.354\times10^{10}$ non-padding tokens in family-packed UniRef50 blocks of 2{,}048
tokens---6{,}000 optimizer iterations at a global batch of $6\times64\times3$ blocks and a 95.69\%
fill ratio, or 1.16 epochs over the 5.95M-block training split. All results use checkpoint
\texttt{ckpt\_6000.pt}
(SHA1 \texttt{6bc0cc93\ldots a95614}) with the \texttt{per\_layer} latent architecture. At test
time the family state $\zfam$ is inferred with 128 posterior steps from a label-free homolog
block of up to 8{,}152 tokens while the backbone stays frozen. Variants are ranked by
length-normalized conditional log-likelihood. ProteinGym v1.3 aggregation follows the official
procedure (Appendix~\ref{app:arch}).

\paragraph{Full-weight arms.}
Both full-weight arms update all 60.1M parameters under the objective of Eq.~\ref{eq:irpo} with the
same labels, splits and five-prompt scoring as the latent arms. The 20-update arm exists to match
the latent arm's optimizer budget; the 25-epoch arm exists to match \citet{bhatnagar2025progen3},
whose Table~6 specifies 25 ProteinGym epochs at every model size. Both epoch counts were therefore
fixed by those two external constraints before any distant-test variant was scored, and no
distant-test label entered the choice. \textbf{We have not run a learning-rate sweep for either
full-weight arm, and we report neither a selection rule nor a seed replication for them}; the
latent and LoRA arms carry both. That asymmetry in reporting discipline is a limitation of the
full-weight rows and a reason to read them as context rather than as a controlled result.

\paragraph{Variant scoring protocols.}
Sequences up to the 2{,}048-token scoring row are scored by full-sequence conditional
log-likelihood. Longer proteins use one of three windowed likelihood-ratio estimators, selected per
assay from the assay's own metadata and never from any score: a mutation-centred crop, a
first-mutation-to-last-mutation span extended by 256 residues, and a leftmost-suffix variant, each
scoring $\log p(\text{variant window}\mid z)-\log p(\text{WT window}\mid z)$ and summing over
windows when a variant's mutations do not fit one. Windows are placed from mutated positions and
the wild-type crop only. 105 of the 217 substitution assays exceed 256 residues and 55 exceed 512,
so a substantial share of the label-free number is computed under a windowed estimator; we did not
ablate the estimator against full-sequence scoring on the assays where both apply.

\begin{table}[!t]
\centering
\caption{\textbf{Cost of reaching the family, within one architecture.} The decoder is held fixed;
only the route from the homolog block to a prediction varies. The in-context column assumes a fully
cached block, which favours it. Lookups are per residue per layer; footprint is what must be
resident per target while variants are scored.}
\label{tab:cost}
\small
\setlength{\tabcolsep}{6pt}
\begin{tabular}{@{}lrrr@{}}
\toprule
 & Through the state & Block in context & Ratio \\
\midrule
Attention lookups / residue / layer & 258 & 8{,}408 & $32.6\times$ \\
Resident per-target footprint & 48\,KiB & 382\,MiB & $8{,}152\times$ \\
Prepaid before scoring & $T{=}128$, 5 prompts & none & --- \\
Variants to break even & \multicolumn{2}{c}{393} & --- \\
\bottomrule
\end{tabular}
\end{table}

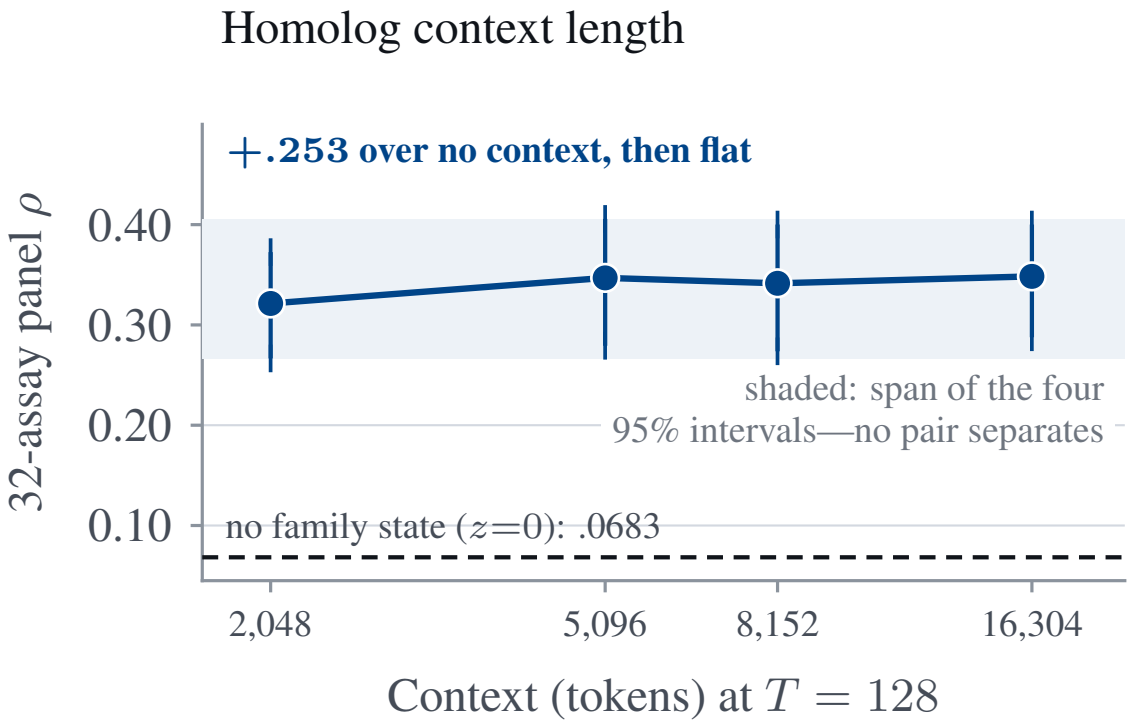
\begin{figure}[!htbp]
\centering
\begin{minipage}{0.55\textwidth}
\centering
\begin{tikzpicture}
\begin{axis}[
  width=\linewidth,height=4.6cm,panel title,
  title={Homolog context length},
  xlabel={Context (tokens) at $T=128$},
  ylabel={32-assay panel $\rho$},
  xmode=log,log basis x={2},
  xmin=1700,xmax=21000,ymin=.045,ymax=.50,
  xtick={2048,5096,8152,16304},
  xticklabels={2{,}048,5{,}096,8{,}152,16{,}304},
  xticklabel style={font=\scriptsize},
  ytick={.10,.20,.30,.40},yticklabels={0.10,0.20,0.30,0.40},
  ymajorgrids,xmajorgrids=false,clip=false]
\addplot[inkPri,densely dashed,line width=.8pt,forget plot]
  coordinates {(1700,.0683) (21000,.0683)};
\node[ann,anchor=south west,inner sep=1pt] at (axis cs:1780,.0730)
  {no family state ($z{=}0$): .0683};
\path[fill=sLatent!7] (axis cs:1700,.2666) rectangle (axis cs:21000,.4057);
\node[annMut,anchor=north east,align=right,inner sep=2pt,fill=white] at (axis cs:20500,.2620)
  {shaded: span of the four\\95\% intervals---no pair separates};
\addplot[sLatent,line width=1.2pt,mark=*,mark size=2.6pt,
  mark options={fill=sLatent,draw=white,line width=.5pt},
  error bars/.cd,y dir=both,y explicit,
  error bar style={sLatent,line width=.8pt},error mark options={sLatent,line width=.7pt}]
  table[x=ctx,y=rho,y error minus=minus,y error plus=plus,row sep=\\] {
  ctx rho minus plus\\
  2048 .3214 .0548 .0512\\
  5096 .3469 .0677 .0588\\
  8152 .3415 .0678 .0586\\
  16304 .3484 .0607 .0517\\};
\node[annBold,anchor=north west,align=left] at (axis cs:1780,.4950)
  {$+.253$ over no context, then flat};
\end{axis}
\end{tikzpicture}
\end{minipage}
\caption{\textbf{Homolog context saturates.} Context at the matched step budget $T=128$ on the same
32-assay panel. The curve rises out of 2{,}048 tokens and is flat thereafter: \emph{no} pair of
context settings is separable---all six paired 95\% intervals span zero, including $5{,}096$ versus
$8{,}152$, whose median favours $8{,}152$. We therefore read this as a saturation point, not a
ranking, and attach no significance claim to the ordering of its three largest settings. Token
budget rather than alignment depth is the binding constraint: on SPG1, whose MSA holds 3{,}109
records, an 8{,}152-token block admits 21 sequences.}
\label{fig:context}
\end{figure}

\paragraph{Homolog block occupancy.}
Token budget, not alignment depth, is what limits the family state. On SPG1, whose ProteinGym MSA
holds 3{,}109 records, an 8{,}152-token block admits 21 sequences at 96--99\% fill. The
context-length sweep of Figure~\ref{fig:context} is therefore also a statement about how many
homologs the state sees, and it is flat above roughly 2{,}048 tokens.

\paragraph{Original supervised write and operating points.}
The residual $\dz$ receives 20 pairwise-preference updates; the adapted state is
$\zadapt=\zfam+\gamma\,\dz$. Two operating points are fixed before any distant-test
evaluation: \emph{raw} ($\alpha=0.2$, $\beta=0.05$, $\gamma=0.75$, lr $=0.03$,
sum pair reduction) and \emph{constrained} ($\alpha=0.4$, $\beta=0.05$,
$\gamma=1.0$, lr $=0.03$, mean pair reduction), where $\alpha$ and $\beta$ are the terms of
Eq.~\ref{eq:irpo} and $\gamma$ scales the learned residual as in \S\ref{sec:method-write}. Blocks hold $n=64$ variants ($n=32$ when the write set is smaller than 1{,}000, following
\citealp{bhatnagar2025progen3}); every strictly ordered pair within a block contributes, giving
roughly 2{,}000 pairs per update, and $\log p_{\mathrm{adapt}}$ is the mean over the five prompt
states. Reference log-likelihoods are cached once at $\dz=0$. The 20 updates are 20 optimizer steps, with
10\% linear warmup and cosine decay to half the peak learning rate. The budget itself came from the
same near-wild-type selection as the rest of the objective: the staged sweep scored inner-validation
Spearman at checkpoint steps $\{1,2,5,10,20\}$, and the selected configuration's median best step
across assays was $20$, the maximum of that grid, so the budget is a boundary value rather than a
demonstrated saturation point; we did not extend the grid. Every adapted arm---latent, weight delta and
activation-space write---receives the same 20 updates, so the matched comparisons hold optimization
budget fixed alongside capacity. What the budget does not establish is any arm's ceiling, and
\S\ref{sec:transfer} shows a longer full-weight schedule is worth considerably more on this
backbone.

Rank-12 LoRA is applied to \texttt{layers.11.attention.wo}, which gives exactly 12{,}288 trainable
values; it shares the labels, objective, frozen backbone and optimizer schedule with the latent
arms. Its learning rate was selected independently: a $\{0.003,0.01,0.03\}$ sweep scored on
near-wild-type training labels with inner validation only, under the pre-declared rule ``maximize
mean per-assay validation Spearman, break ties toward the lower rate'', giving mean validation
Spearman $.4425$, $.4315$ and $.4079$ respectively and selecting $0.003$. No distant-test label
entered that selection. Confidence intervals are paired
assay bootstraps with 100k resamples at seed 1337.

\paragraph{Protocol for the additional low-label controls.}
The additional comparison uses the same eight parent splits, with
128 available labels including validation. Each method independently selects
its learning rate from eight candidates using 103 fitting and 25 validation
examples, then refits on all 128 labels for 100 updates. Seeds 1337, 2027,
and 2029 vary the labelled subset and optimizer order. All methods and seeds
share fixed test subsets of up to 4,096 variants per assay, totaling 30,693,
instead of the complete 822,049-variant test panel. The final learning-rate
grids follow expansions based only on validation-boundary selections;
test scores do not select rates. Native methods share the five family states
and IRPO objective; latent residuals use evaluation scale .75 and LoRA
updates use 1.0. The external baseline uses the completed deterministic
ProGen3 runs. Reported means average the three seeds; paired intervals
resample assays after averaging seeds within each assay. Family sensitivity
combines the four related fluorescent-protein assays into one of five groups.
These exploratory intervals are conditional on the evaluated tasks, fixed
checkpoint, seed set, and protocol.

\paragraph{Generation.}
Measured-library steering uses $q_z(v)\propto p(v\mid z)^{1/\tau}$ at $\tau=1$ and reports
top-decile fitness mass. Decoding allows substitutions only at assay-mutable positions, with
budgets $m\in\{1,2,3,5\}$ and 500 proposals per cell; the independent score is a five-model
ESM-1v ensemble with a hierarchical assay-by-proposal bootstrap (10{,}000 resamples, seed
20260824). Generative-competence diagnostics use 100 trajectories per condition on GFP, SPG1
and CAPSD.

\paragraph{Replication and prompt ensembling.}
Optimizer-order reseeding (seeds 1337/2027/2029) gives adapted eight-assay means of
.5182/.5120/.5123, i.e.\ $0.5142\pm0.0035$ (sample SD across seeds); the seed-averaged lift is
$+0.1597$ with paired assay-bootstrap 95\% interval $[+0.082,+0.263]$. Before the supervised
write, a five-prompt family ensemble beats the best single prompt by $+0.0138$ (.3545 versus
.3407); after the write the gap is $+0.0040$ (.5182 versus .5142) and all five single prompts
land in $[.4863,.5142]$.

\paragraph{Test-time grid for the label-free write.}
The context sweep (Figure~\ref{fig:context}) uses a 32-assay length-stratified ProteinGym panel with exactly eight
assays per length bucket (128--256, 256--512, 512--1024 and $>$1024 residues), the same
checkpoint as everywhere else, and the headline scoring protocol held fixed
(\texttt{poet\_neighbors} homolog sampling over max-identity thresholds
$\{1.0,0.95,0.9,0.7,0.5\}$, fast learning rate 0.34 with cosine decay, mutation-span scoring).
\paragraph{Posterior steps (Figure~\ref{fig:testtime}).} Run over all 217 substitution assays at
8{,}152-token context: .2089 ($T{=}16$), .2824 ($T{=}32$), .3413 ($T{=}64$), .3595 ($T{=}128$),
against .0597 with no family state. Mutants per assay are capped at 5{,}000 by a subsample seeded
on the assay id, so every cell scores the same variants; on six published baselines the cap shifts
grouped Spearman by $-.0004$ to $-.0007$, and on our own checkpoint $T{=}128$ capped gives .3595
against .3605 uncapped. Paired assay bootstrap over the 217 assays, 20{,}000 resamples: each
doubling is positive with an interval excluding zero ($+.0735$ $[+.063,+.085]$, $+.0590$
$[+.047,+.071]$, $+.0182$ $[+.010,+.027]$), and end to end $+.1506$ $[+.131,+.171]$ on 189 of 217
assays.

\paragraph{Homolog context (Figure~\ref{fig:context}).} Run on the 32-assay length-stratified
panel (eight assays per length bucket) at $T{=}128$, every cell an equal-assay mean over all 32:
.3214 (2{,}048 tokens), .3469 (5{,}096), .3415 (8{,}152), .3484 (16{,}304). No pair of settings is
separable---all six paired 95\% intervals span zero, including 5{,}096 versus 8{,}152, whose median
favours 8{,}152---so the panel is read as a saturation point and not as a ranking.

\begin{table}[!t]
\centering
\caption{\textbf{Near-wild-type write, distant-variant test.} $k$ is the largest substitution
count seen during adaptation; the test set holds every variant beyond it. Both predeclared
latent arms improve all eight assays.}
\label{tab:assays}
\small
\setlength{\tabcolsep}{5pt}
\begin{tabular}{@{}lrrrrrrr@{}}
\toprule
Assay & $k$ & Write labels & Distant test & $\zfam$ & Raw & Constr. & Raw $-\,\zfam$ \\
\midrule
D7PM05\_CLYGR & 1 & 1{,}169 & 23{,}346  & .4456 & .5551 & .5130 & $+.1095$ \\
GFP\_AEQVI    & 1 & 1{,}084 & 50{,}630  & .6643 & .7106 & .6897 & $+.0463$ \\
Q6WV12\_9MAXI & 1 & 1{,}141 & 30{,}260  & .3401 & .4681 & .4118 & $+.1280$ \\
Q8WTC7\_9CNID & 1 & 1{,}201 & 32{,}309  & .2393 & .3852 & .3253 & $+.1459$ \\
GCN4\_YEAST   & 4 & 617     & 2{,}021   & .2881 & .3545 & .3543 & $+.0664$ \\
SPG1\_STRSG   & 2 & 2{,}167 & 147{,}193 & $-.0492$ & .4586 & .3906 & $+.5078$ \\
CAPSD\_AAV2S  & 1 & 532     & 41{,}796  & .4032 & .6450 & .6273 & $+.2418$ \\
HIS7\_YEAST   & 2 & 1{,}643 & 494{,}494 & .5044 & .5684 & .5622 & $+.0640$ \\
\midrule
\textbf{Mean} & --- & \textbf{9{,}554} & \textbf{822{,}049} & \textbf{.3545} & \textbf{.5182}
  & \textbf{.4843} & $\mathbf{+.1637}$ \\
\bottomrule
\end{tabular}
\end{table}

\section{Same-split comparison: provenance and caveats}
\label{app:external-notes}

\paragraph{What a bigger backbone buys, and what it costs.}
Four published methods report on these exact splits (Table~\ref{tab:external}), and our latent arm
is below all of them on ranking accuracy. Fully fine-tuning our own 60.1M backbone for 25 epochs reaches
\textbf{.6776}, which is within .005 of ProGen3-46B IRPO's .673 and below ConFit's .679. We report
that as a method-class-matched comparison rather than an interface result, with two asymmetries
stated together: our model reads a homolog block and the ProGen models read only the query
sequence, which favours us; and their backbones and token budgets are far larger, which favours
them. The optimization budget \emph{is} matched---\citet{bhatnagar2025progen3} report 25
ProteinGym epochs at every model size in their Table~6, and our converged arm uses 25 epochs;
our separate 20-update arm (.5427) is a different, deliberately short-budget arm and is not the
comparison point. The .005 difference carries no interval on
either side. Every weight-space row in that table costs a model copy per assay. What separates
.4657 from .5182 is the destination at a fixed budget; what separates .5182 from .5427 and .6776 is
optimization budget on one backbone; and what separates those from the ProGen rows is a different
backbone entirely. We make no claim on the last of those.

KERMUT and ConFit are supervised methods of a
different class again and are included only to locate the frontier.

For storage context, one 48\,KiB adapted state is $4{,}888\times$ smaller than an fp32 copy of our
own 60.1M backbone ($\approx$229\,MiB), roughly $27{,}600\times$ smaller than ProGen3-339M, and
about $3.7\times10^{6}$ times smaller than ProGen3-46B. The headline $.5182$ uses a five-prompt
ensemble and therefore five states, 240\,KiB, dividing each of those ratios by five ($977\times$,
$5{,}500\times$, $7.4\times10^{5}$); a single-prompt deployment costs 48\,KiB and scores
$.4863$--$.5142$ depending on which prompt is fixed in advance (Appendix~\ref{app:details}).

\section{Adaptation anatomy}
\label{app:anatomy}

\paragraph{What is in the space.}
\label{sec:anatomy}
Three measurements say what kind of object the state is. \emph{Supervision writes directions, not
scale}: rescaling the family state does almost nothing---one global gain moves the eight-assay mean by
$+0.0004$ and twelve per-layer gains by $+0.0028$---while a single rank-1 \emph{direction}, 536
values, recovers 44\% of the full write's lift, distributed across all twelve layers with a mild bias
toward the last third. \emph{One pre-declared parameter trades fitness against naturalness on the
same object}: the write moves the model off the natural-sequence distribution and $\gamma$ sets how
far, so our constrained operating point gives up 21\% of the fitness lift to remove \textbf{74\%} of
the write's likelihood cost on an identity-disjoint natural-family holdout and still lands above
matched LoRA, with the same movement visible in generation (\S\ref{sec:generation}); both endpoints
were fixed before any distant-test variant was scored, so a deployment picks a point on that
trade-off without re-tuning. \emph{Homologs and labels write complementary information into the same
values}: labels alone lift the $z=0$ cell to $.3184$, homologs alone reach $.3545$ with no label, and
the joint write is worth 85\% of the sum of the two gains (Table~\ref{tab:routing}).

\begin{table}[!htbp]
\centering
\caption{\textbf{Capacity ladders.} Equal-assay mean $\rho$ on the eight distant-variant test
sets. Both families of writes use the same frozen backbone, labels, and objective. The first
two latent rows can only rescale the family state.}
\label{tab:ladder}
\small
\setlength{\tabcolsep}{6pt}
\begin{tabular}{@{}lrr@{}}
\toprule
Trainable values & Latent $\rho$ & LoRA $\rho$ \\
\midrule
1 (global scale)      & .3549 & --- \\
12 (per-layer scale)  & .3573 & --- \\
536 (rank-1 direction)& .4270 & --- \\
1{,}024 (LoRA $r{=}1$)& ---   & .4312 \\
1{,}072 (rank-2)      & .4390 & --- \\
2{,}048 (LoRA $r{=}2$)& ---   & .4397 \\
2{,}144 (rank-4)      & .4508 & --- \\
4{,}096 (LoRA $r{=}4$)& ---   & .4441 \\
12{,}288 (full / $r{=}12$) & \textbf{.5182} & .4657 \\
\bottomrule
\end{tabular}
\end{table}

\begin{table}[!htbp]
\centering
\caption{\textbf{Layerwise write energy.} Equal-assay mean of each layer's share of
$\lVert\dz_l\rVert_F^2$, in percent; a uniform write would put 8.33\% in every layer. The two
operating points share the same depth-biased routing profile.}
\label{tab:layers}
\scriptsize
\setlength{\tabcolsep}{4.1pt}
\begin{tabular}{@{}lrrrrrrrrrrrr@{}}
\toprule
Layer & 1 & 2 & 3 & 4 & 5 & 6 & 7 & 8 & 9 & 10 & 11 & 12 \\
\midrule
Raw & 7.185 & 7.009 & 7.547 & 7.360 & 7.811 & 6.730 & 8.282 & 8.819 & 9.677 & 7.797 & 10.037 & 11.748 \\
Constrained & 5.886 & 7.607 & 7.069 & 7.261 & 7.726 & 6.635 & 9.084 & 8.854 & 9.910 & 7.213 & 10.376 & 12.379 \\
\bottomrule
\end{tabular}
\end{table}

\paragraph{Naturalness is a dial, and the write sets it.}
The write moves the model away from the natural-sequence distribution, and the amount is
tunable. The constrained operating point removes \textbf{74\%} of the write's likelihood cost
on an identity-disjoint natural-family holdout while retaining \textbf{79\%} of its fitness
lift, and still lands above matched LoRA. The same movement shows up
in generation: amino-acid composition KL to the natural family rises from .0360 under $\zfam$ to
.1201 under the raw write (Table~\ref{tab:competence}). Both endpoints were
fixed before any test evaluation, so a deployment can pick a point on the
accuracy--naturalness dial without re-tuning. The write also removes the model's dependence
on prompt ensembling: the five-prompt ensemble beats the \emph{best} single prompt by $+0.0138$
before the write and $+0.0040$ after it. A deployment must fix its prompt in advance, and the five
adapted single-prompt scores span $[.4863,.5142]$, so dropping four of five scoring passes costs
between $.004$ and $.032$ depending on that choice---the upper end is 60\% of the latent's
advantage over matched LoRA, so we do not recommend a single prompt without per-target validation
(Appendix~\ref{app:details}).

\paragraph{Depth profile of the write.}
The write is distributed across depth rather than concentrated at one adapter site, with a mild
bias toward the last third of the network, and the two operating points share that profile
(Table~\ref{tab:layers}).

\paragraph{Likelihood cost of the write.}
On an identity-disjoint natural-family holdout, mean perplexity rises from 11.86 under $\zfam$
to 23.71 under the raw write (worse on 8/8 assays) and to 14.89 under the constrained write
(worse on 7/8; one assay improves). The constrained arm is not likelihood-preserving; it costs
74\% less likelihood than the raw arm and keeps 79\% of its fitness lift.

\FloatBarrier

\section{Extended limitations}
\label{app:limitations}

\paragraph{Release.}
We will release the pretrained checkpoint, the family-packed block construction, the posterior inference and
write code, and the per-assay states behind every arm in this paper, so that the latent space
itself---not only the numbers read off it---is the artifact.

\paragraph{Where the numbers sit, and how far each dial goes.}
PROPEL is not the most accurate predictor on either task. Read label-free it sits among
alignment-reading methods rather than above them: a site-independent frequency profile built from the
same alignments reaches $.359$ against our $.360$, and homolog-conditioned and structure-aware methods
lead the benchmark (Table~\ref{tab:zeroshot-full}). On the eight supervised splits a 515-value
likelihood-ratio head reaches $.5329$ against the latent arm's $.5182$, and the full-weight arm at
matched updates reaches $.5427$; eight paired assays cannot separate that from the latent
($\Delta=-0.0245$, 95\% CI $[-0.053,+0.006]$) and the point estimate favours it, so that comparison is
a failure to separate and not an equivalence result. The read-side compute dial is bounded and
visibly so: the three doublings return $+.0735$, $+.0590$ and $+.0182$, and extrapolating that decay
puts the ceiling between $.37$ and $.38$, short of the v1.3 leaders; we have not run $T{=}256$ to test
the extrapolation. Homolog context length is the weaker and flatter dial, saturating by roughly
5{,}000 tokens with no pair of settings separable (Figure~\ref{fig:context}), so $8{,}152$ is an
operating point nothing measurably beats rather than a peak. The matched-budget result is established
at the raw operating point and not at both: the constrained arm is $+0.0186$ over matched LoRA with a
95\% interval of $[-0.003,+0.039]$ and 5/8 wins---the same sign, unresolved at this sample size.

\paragraph{What the evaluation panel does and does not support.}
Four of the eight supervised assays are green-fluorescent-protein homologs scored by fluorescence, so
an assay-level bootstrap that treats them as exchangeable is optimistic and the effective number of
families is five. ``Distant'' also means different things across the panel: HIS7 and the four
fluorescent proteins are genuine extrapolation to unseen positions, while SPG1 and CAPSD are saturated
combinatorial windows whose held-out sets are higher-order combinations of positions their write sets
already cover, which is why \S\ref{sec:transfer} reports the panel with both removed. The original label budget
is fixed by the benchmark; \S\ref{sec:low-label-controls} adds a separate 128-label evaluation.
These settings measure near-wild-type-to-distant transfer at specified label budgets.
The $z=0$ cell is a point the decoder never saw in training, so it
upper-bounds the state's contribution rather than isolating it, and the $85\%$ decomposition in
Table~\ref{tab:routing} is descriptive only. Our two operating points are two declared settings of
$\gamma$, not a dose--response.

\paragraph{What the generation evidence covers.}
Per-assay steering effects are heterogeneous: relative to the family state the raw write improves
top-decile mass on 5/8 assays and worsens it on three, and two assays supply $76\%$ of the $+.1956$
mean (Table~\ref{tab:steer}). At the decoded-proposal level the fitness-aligned versus shuffled
contrast is not resolved at this sample size. ESM-1v is external to our model but is not an
independent instrument for family membership, since it is a likelihood model of the same
natural-sequence universe our backbone was pretrained on, and the unconditioned $z=0$ baseline it is
compared against is weak. Conditioning has two costs: sampled trajectories retain a $.89$--$.91$
canonical-residue rate where $z=0$ and natural sequences are at $1.00$, so conditioning is what
introduces the non-canonical tokens and masking the sampling logits would remove them; and the fitness
write partly undoes the family conditioning it is layered on, with composition KL rising from $.0360$
under $\zfam$ to $.1201$ under the raw write against $.1416$ at $z=0$.

\paragraph{Controls we did not run.}
The original matched comparison varies the destination but not the injection topology. The activation-space
prefix arm of \S\ref{sec:locus}, which has the shape and site of $u$ with the prior, the KL and
$U_\theta$ removed, addresses the \emph{latent-variable} structure and is not separable from the
latent ($-0.0061$, 95\% CI $[-0.015,+0.007]$). The additional comparison in
\S\ref{sec:low-label-controls} includes rank-1 LoRA across all twelve output
projections at exactly $12{,}288$ values. We have not run the tiny-capacity
weight baselines $\mathrm{(IA)}^3$ and
BitFit \citep{liu2022ia3,benzaken2022bitfit}, a training-free protein steering baseline
\citep{huang2025steeringplm}, a one-hot site-independent ridge on the write labels
\citep{hsu2022augmented}---the natural baseline for a saturated combinatorial design like
SPG1---or a write into a site-independent profile, which would test whether the advantage is the
destination or the write. We report no head-to-head against PRIMO \citep{teufel2025primo}, whose
splits differ from ours. Our generation claims concern the decoder's output
distribution---composition, family preference, and the fitness region of a measured library---and
we make no claim that decoded sequences are members of the target family; the identity statistics in
Table~\ref{tab:competence} bound that directly. Scoring decoded proposals against the assays' own
measured values, rather than against a likelihood model, is the evaluation we would add next.

\paragraph{Cost we did not normalize.}
We report per-target storage rather than wall-clock. Filling the state costs $T=128$
forward-backward passes over an 8{,}152-token block per prompt, paid once per target; scoring a
variant afterwards is one forward pass over that variant. We have not normalized either against the
per-variant cost of an in-context homolog model, which pays its context on every sequence scored.

\paragraph{Contamination and replication.}
The pretraining corpus is UniRef50, so the assay targets and their homologs are present in it, as
they are for every protein language model evaluated on ProteinGym; we performed no decontamination.
This matters more for us than for a single-sequence model, because our claim is that $\zfam$ is
inferred at test time from a target's homologs rather than recalled from pretraining, and the $z=0$
ablation does not separate those hypotheses. A state inferred from an unrelated family, scored on
the ranking task, would; we run that control for generation but not for ranking. All results come
from one checkpoint, and replication on an independently trained backbone is future work.

\section{Generation diagnostics}
\label{app:generation}

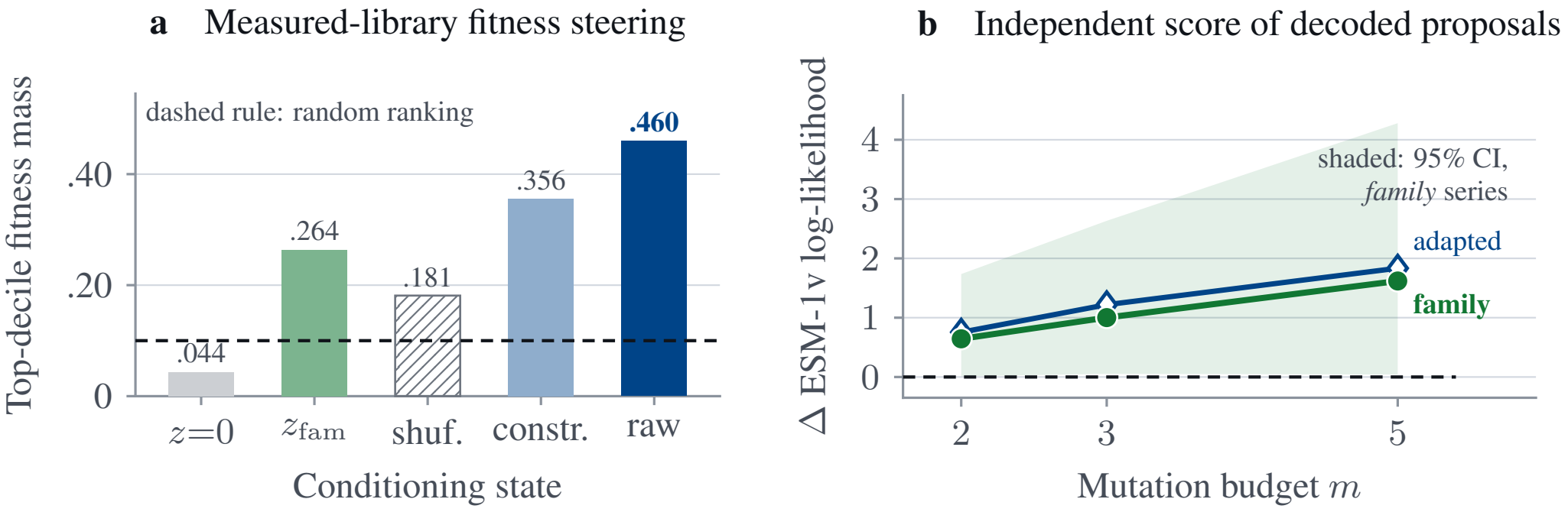
\begin{figure}[!htbp]
\centering
\begin{subfigure}[t]{0.475\textwidth}
\centering
\begin{tikzpicture}
\begin{axis}[
  width=\linewidth,height=4.2cm,panel title,
  title={\textbf{a}\quad Measured-library fitness steering},
  ylabel={Top-decile fitness mass},
  xmin=.42,xmax=5.58,ymin=0,ymax=.545,
  xtick={1,2,3,4,5},
  xticklabels={$z{=}0$,$\zfam$,shuf.,constr.,raw},
  xlabel={Conditioning state},
  ytick={0,.2,.4},yticklabels={0,.20,.40},
  ymajorgrids,xmajorgrids=false,clip=false]
\addplot[ybar,bar width=16pt,draw=none,fill=sBase!45]        coordinates {(1,.0436)};
\addplot[ybar,bar width=16pt,draw=none,fill=sHomolog!55]     coordinates {(2,.2641)};
\addplot[ybar,bar width=16pt,draw=inkMut,line width=.5pt,fill=none,
         pattern=north east lines,pattern color=inkMut]      coordinates {(3,.1812)};
\addplot[ybar,bar width=16pt,draw=none,fill=sConstrained!60] coordinates {(4,.3559)};
\addplot[ybar,bar width=16pt,draw=none,fill=sLatent]         coordinates {(5,.4597)};
\draw[inkPri,densely dashed,line width=.8pt] (axis cs:.42,.10)--(axis cs:5.58,.10);
\node[ann,anchor=north west,inner sep=1pt] at (axis cs:.47,.540)
  {dashed rule: random ranking};
\node[ann,anchor=south] at (axis cs:1,.0500) {.044};
\node[ann,anchor=south] at (axis cs:2,.2700) {.264};
\node[ann,anchor=south] at (axis cs:3,.1870) {.181};
\node[ann,anchor=south] at (axis cs:4,.3620) {.356};
\node[annBold,anchor=south] at (axis cs:5,.4655) {.460};
\end{axis}
\end{tikzpicture}
\end{subfigure}\hfill
\begin{subfigure}[t]{0.505\textwidth}
\centering
\begin{tikzpicture}
\begin{axis}[
  width=\linewidth,height=4.2cm,panel title,
  title={\textbf{b}\quad Independent score of decoded proposals},
  xlabel={Mutation budget $m$},ylabel={$\Delta$ ESM-1v log-likelihood},
  xmin=1.6,xmax=5.95,ymin=-.35,ymax=4.75,
  xtick={2,3,5},ytick={0,1,2,3,4},
  ymajorgrids,xmajorgrids=false,clip=false]
\addplot[inkPri,densely dashed,line width=.8pt,forget plot]
  coordinates {(1.6,0) (5.4,0)};
\addplot[name path=famLo,draw=none,forget plot]
  coordinates {(2,.0127) (3,.0523) (5,.0415)};
\addplot[name path=famHi,draw=none,forget plot]
  coordinates {(2,1.7358) (3,2.6333) (5,4.2797)};
\addplot[sHomolog,opacity=.11,forget plot] fill between[of=famLo and famHi];
\addplot[sLatent,line width=1.3pt,mark=diamond*,mark size=3.1pt,
  mark options={fill=white,draw=sLatent,line width=.9pt}]
  coordinates {(2,.7549) (3,1.2190) (5,1.8342)};
\addplot[sHomolog,line width=1.5pt,mark=*,mark size=2.6pt,
  mark options={fill=sHomolog,draw=white,line width=.5pt}]
  coordinates {(2,.6438) (3,1.0016) (5,1.6188)};
\node[serLab,text=sLatent,anchor=south west] at (axis cs:5.06,1.92) {adapted};
\node[serLab,text=sHomolog,font=\scriptsize\bfseries,anchor=north west]
  at (axis cs:5.06,1.52) {family};
\node[ann,anchor=north east,align=right] at (axis cs:5.80,3.95)
  {shaded: 95\% CI,\\\emph{family} series};
\end{axis}
\end{tikzpicture}
\end{subfigure}\caption{\textbf{One state, written two ways, moves both the fitness region and the family the
frozen decoder produces.} (a) Top-decile measured-fitness mass under the induced distribution
$q_z$, equal-assay means over eight assays; .10 is what a random ranking gives, and the
shuffled-reward arm (hatched) is the same pipeline with permuted labels. Per-assay effects are
heterogeneous (5/8 positive; Table~\ref{tab:steer}). (b) ESM-1v ensemble score of 500 decoded
proposals per assay per cell relative to unconditioned decoding. The shaded band is the asymmetric
95\% hierarchical (assay $\times$ proposal) bootstrap on the \emph{family} series; it is an
absolute, unpaired interval, and the paired adapted-minus-family differences it does not describe
are $+.111$, $+.217$ and $+.215$. Only means are stored for the adapted series. The family-swap
diagnostic is Figure~\ref{fig:familyswap}.}
\label{fig:generation}
\end{figure}

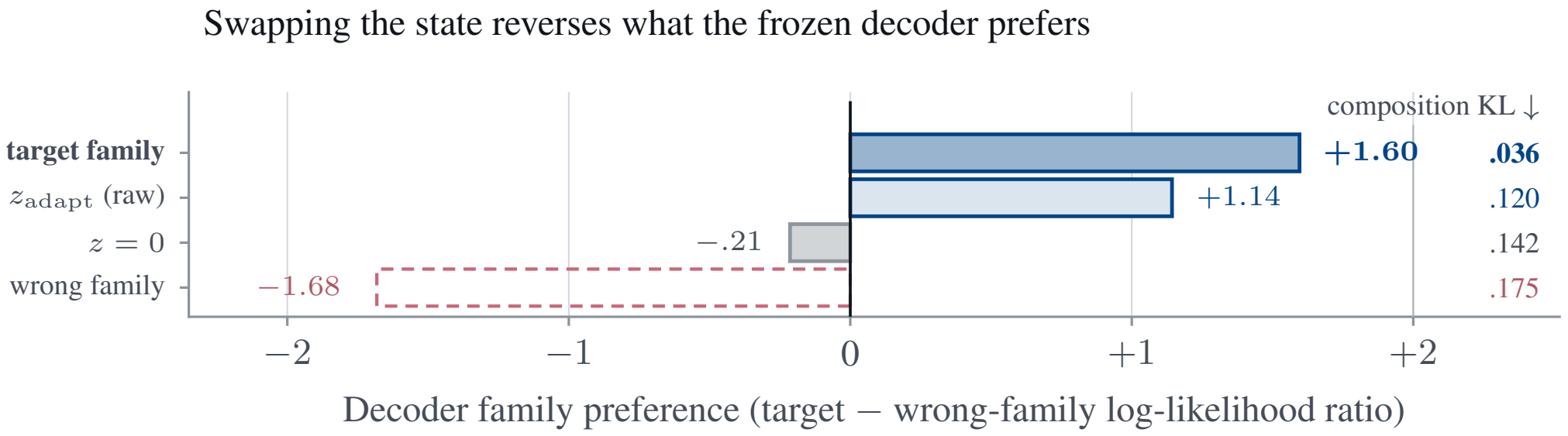
\begin{figure}[!htbp]
\centering
\begin{subfigure}[t]{0.98\textwidth}
\centering
\begin{tikzpicture}
\begin{axis}[
  width=.97\linewidth,height=3.5cm,panel title,
  title={Swapping the state reverses what the frozen decoder prefers},
  xlabel={Decoder family preference (target $-$ wrong-family log-likelihood ratio)},
  xmin=-2.35,xmax=2.52,ymin=.35,ymax=5.35,
  xtick={-2,-1,0,1,2},xticklabels={$-2$,$-1$,0,$+1$,$+2$},
  ytick={1,2,3,4},
  yticklabels={wrong family,$z=0$,$\zadapt$ (raw),\textbf{target family}},
  yticklabel style={font=\scriptsize},
  xmajorgrids,ymajorgrids=false,clip=false]
\addplot[xbar,bar width=9pt,draw=sLatent,fill=sLatent!40,line width=.9pt]
  coordinates {(1.596,4)};
\addplot[xbar,bar width=9pt,draw=sLatent,fill=sLatent!14,line width=.9pt]
  coordinates {(1.143,3)};
\addplot[xbar,bar width=9pt,draw=sBase,fill=sBase!40,line width=.9pt]
  coordinates {(-.214,2)};
\addplot[xbar,bar width=9pt,draw=divNeg,fill=none,densely dashed,line width=.8pt]
  coordinates {(-1.682,1)};
\draw[inkPri,line width=.7pt] (axis cs:0,.35)--(axis cs:0,5.15);
\draw[axisRl!70,line width=.4pt] (axis cs:2.00,.35)--(axis cs:2.00,4.62);
\node[annBold,anchor=west] at (axis cs:1.66,4) {$+1.60$};
\node[ann,text=sLatent,anchor=west] at (axis cs:1.21,3) {$+1.14$};
\node[ann,anchor=east] at (axis cs:-.29,2) {$-.21$};
\node[ann,text=divNegTx,anchor=east] at (axis cs:-1.79,1) {$-1.68$};
\node[ann,anchor=east] at (axis cs:2.47,5.00) {composition KL $\downarrow$};
\node[annBold,anchor=east] at (axis cs:2.47,4) {.036};
\node[ann,text=sLatent,anchor=east] at (axis cs:2.47,3) {.120};
\node[ann,anchor=east] at (axis cs:2.47,2) {.142};
\node[ann,text=divNegTx,anchor=east] at (axis cs:2.47,1) {.175};
\end{axis}
\end{tikzpicture}
\end{subfigure}
\caption{\textbf{Swapping the state reverses what the frozen decoder prefers.} Equal-assay means
over GFP, SPG1 and CAPSD, 100 trajectories per condition. Target- and wrong-family states flip the
sign of the decoder's preference (AUROC 1.0 on all three families); composition KL to the natural
family is printed at right (held-out natural sequences: .0003). The preference score is a decoder
self-consistency diagnostic, not an independent family classifier, and the AUROC is saturated on a
contrast separable by length and composition alone.}
\label{fig:familyswap}
\end{figure}

\begin{table}[!htbp]
\centering
\caption{\textbf{Per-assay change in top-decile measured-fitness mass relative to the family
state.} Equal-assay means are $-0.0829$ (shuffled reward), $+0.0918$ (constrained) and
$+0.1956$ (raw). Per-assay effects are heterogeneous: the raw and constrained writes are
positive on 5/8 assays and the shuffled control on 3/8, and SPG1 and Q6WV12 supply 76\% of the raw
write's mean. The raw and constrained entries for SPG1 are identical to four decimals because both
saturate: each puts essentially all of the mass ($0.99999$ and $1.00000$) in the top decile of a
library whose top decile is $14{,}720$ of $147{,}193$ variants, so the two arms cannot be
distinguished on that assay by this statistic. Absolute top-decile mass for the same
conditions is .0436 ($z=0$), .2641 ($\zfam$), .1812 (shuffled), .3559 (constrained) and .4597
(raw), against .10 for a random ranking.}
\label{tab:steer}
\small
\setlength{\tabcolsep}{7pt}
\begin{tabular}{@{}lrrr@{}}
\toprule
Assay & Shuffled reward & Constrained & Raw \\
\midrule
CAPSD   & $-.2883$ & $-.1036$ & $-.1359$ \\
GFP     & $+.0342$ & $-.0261$ & $-.0535$ \\
GCN4    & $-.0983$ & $-.1089$ & $-.0015$ \\
HIS7    & $+.0861$ & $+.0917$ & $+.1099$ \\
D7PM05  & $-.0337$ & $+.0359$ & $+.1476$ \\
Q8WTC7  & $-.0648$ & $+.0870$ & $+.3136$ \\
Q6WV12  & $+.0211$ & $+.1197$ & $+.5455$ \\
SPG1    & $-.3191$ & $+.6389$ & $+.6389$ \\
\midrule
\textbf{Equal-assay mean} & $\mathbf{-.0829}$ & $\mathbf{+.0918}$ & $\mathbf{+.1956}$ \\
\bottomrule
\end{tabular}
\end{table}

\paragraph{Decoded-proposal contrasts.}
The family-conditioned advantage over unconditioned decoding is $+0.6438$
$[+0.0127,+1.7358]$ at $m=2$, $+1.0016$ $[+0.0523,+2.6333]$ at $m=3$, $+1.6188$
$[+0.0415,+4.2797]$ at $m=5$, and $+1.0881$ $[+0.0317,+2.8746]$ pooled; all four intervals
exclude zero. Adapted conditioning is also positive against unconditioned decoding
($+0.7549$, $+1.2190$, $+1.8342$; pooled $+1.2694$ raw and $+1.3490$ constrained; means only).
At $m=1$ the corresponding means are $+0.3224$ (family), $+0.3574$ (adapted raw), $+0.3935$
(adapted constrained), and $+0.1890$ for adapted raw against the shuffled control. Two further
contrasts are not resolved at this sample size and we make no claim from them: adapted raw
minus shuffled pooled is $+0.6114$ $[-0.1064,+1.5892]$, and adapted raw minus family pooled is
$+0.1813$ $[-0.4535,+1.0897]$.

\begin{table}[!htbp]
\centering
\caption{\textbf{Generative competence over GFP, SPG1 and CAPSD}, 100 trajectories per
condition. Target conditioning gives the lowest composition KL and reverses the decoder's
family preference relative to a wrong-family state; that preference measures decoder
self-consistency rather than independent recognition. Target-versus-wrong AUROC is exactly 1.0 on all three families, as is the adapted-versus-wrong and
the held-out natural-versus-wrong comparison. Three saturated AUROCs do not validate the probe:
GFP, SPG1 and the AAV2 capsid are 238, 448 and 735 residues with unrelated folds, so this contrast
is separable on length and composition alone, and the probe cannot resolve anything finer. A
composition-matched shuffle control and a within-family contrast (the four fluorescent proteins of
our own panel are homologs at 20--30\% identity) are the tests that would. Sampled trajectories retain a .89--.91
canonical-token rate (failures are kept, not resampled), and maximum identity to natural
inference sequences stays near .26 against .957 for held-out natural sequences, so these are
family-level rather than sequence-level competence results.}
\label{tab:competence}
\scriptsize
\setlength{\tabcolsep}{4.6pt}
\begin{tabular}{@{}lrrrrr@{}}
\toprule
Conditioning & Canonical rate & Composition KL $\downarrow$ & Max identity & Pairwise identity & Family preference \\
\midrule
$z=0$ & 1.00 & .1416 & .2643 & .2678 & $-.214$ \\
$\zfam$ (target) & .91 & \textbf{.0360} & .2692 & \textbf{.2500} & $\mathbf{+1.596}$ \\
$\zfam$ (wrong family) & .91 & .1748 & .2579 & .2719 & $-1.682$ \\
$\zadapt$ (raw) & .89 & .1201 & .2636 & .2617 & $+1.143$ \\
\midrule
\emph{Held-out natural family} & 1.00 & \emph{.0003} & \emph{.9572} & \emph{.5947} & --- \\
\bottomrule
\end{tabular}
\end{table}

\end{document}